\documentclass{article}
\usepackage[T1]{fontenc}
\usepackage{microtype,graphicx,booktabs,multirow,tabularx}
\usepackage{amsmath,amssymb,mathtools}
\usepackage{xcolor}
\usepackage{tikz}
\usetikzlibrary{arrows.meta,positioning,calc}
\usepackage[hyperfootnotes=false]{hyperref}
\usepackage{xurl,bookmark,refcount}

\usepackage[preprint]{icml2027}
\renewcommand{\today}{December 30, 2026}
\usepackage{amsthm}
\usepackage{enumitem}
\usepackage{placeins}
\definecolor{petrol}{HTML}{0A5964}
\definecolor{coral}{HTML}{A34321}
\definecolor{slate}{HTML}{3A4D63}
\definecolor{sky}{HTML}{EBF5F4}
\definecolor{peach}{HTML}{FAF1EB}
\colorlet{lead}{petrol}
\colorlet{other}{coral}
\definecolor{amph}{HTML}{627382}
\definecolor{qsmall}{HTML}{4763BC}
\definecolor{qwide}{HTML}{9C54A0}

\newcommand{\modelglyph}[1]{\raisebox{.4ex}[0pt][0pt]{\makebox[5.8pt][c]{\tikz[x=1pt,y=1pt,baseline=0pt]{\csname dot#1\endcsname}}}\hspace{2pt}}
\hypersetup{pdfsubject={Preprint. Full-duplex dialogue evaluation and evidence-aware retrieval.},colorlinks=true,linkcolor=petrol,citecolor=petrol,urlcolor=petrol}

\newcommand{\fixed}{\textsc{Fixed}}
\newcommand{\wait}{\textsc{Wait}}
\newcommand{\src}{\textsc{Source}}
\newcommand{\refc}{\textsc{Reference}}

\newcommand{\ieq}[1]{Equation~\eqref{#1}}
\newcommand{\tab}[1]{Table~\ref{tab:#1}}
\newcommand{\fig}[1]{Figure~\ref{fig:#1}}
\newcommand{\secx}[1]{Section~\ref{sec:#1}}
\newcommand{\ind}{\mathbf{1}}
\newcommand{\HD}[1]{\textbf{#1}\enspace}
\newcolumntype{Y}{>{\raggedright\arraybackslash}X}

\setlist[enumerate]{leftmargin=*,topsep=3pt,itemsep=3pt,parsep=1pt}
\icmltitlerunning{AICC Bench: Search Decisions and Answer Delivery in Full-Duplex Dialogue}
\begin{document}
\twocolumn[
\icmltitle{AICC Bench: Do Full-Duplex Assistants Search When Needed\texorpdfstring{\\}{} and Deliver Correct Answers in Time?}
\begin{icmlauthorlist}
\icmlauthor{Sungguk Cha}{}
\end{icmlauthorlist}
\icmlcorrespondingauthor{Sungguk Cha}{\mbox{\href{mailto:sungguk@lguplus.co.kr}{sungguk@lguplus.co.kr}}}
\icmlkeywords{full-duplex speech, selective retrieval, dialogue evaluation, spoken question answering}
\vskip 0.15in
{
\noindent\begin{minipage}{\textwidth}
\captionsetup{type=figure}
\centering
\begingroup
\definecolor{docInk}{HTML}{2B5B8D}
\definecolor{webInk}{HTML}{8E520F}
\begin{tikzpicture}[x=1pt,y=1pt,inner sep=0pt,outer sep=0pt,
    gridline/.style={draw=slate!30,line width=.36pt},
    scaleText/.style={font=\sffamily\fontsize{6.5}{7}\selectfont,fill=white,inner sep=.6pt,text=slate},
    leadLine/.style={draw=lead,line width=1.25pt,line join=round},
    otherLine/.style={draw=other,line width=1.05pt,dash pattern=on 3.4pt off 1.35pt,line join=round}]
  \tikzset{amphLine/.style={draw=amph,line width=.67pt,densely dotted},
           qsmallLine/.style={draw=qsmall,line width=.66pt,dash pattern=on 3pt off 1pt on .75pt off 1pt},
           qwideLine/.style={draw=qwide,line width=.65pt,dash pattern=on 1.4pt off 1.25pt}}
  \newcommand{\markAt}[2]{\begin{scope}[shift={#2}]\csname dot#1\endcsname\end{scope}}
  \tikzset{
    metric/.style={font=\sffamily\bfseries\fontsize{7.2}{8}\selectfont},
    value/.style={anchor=east,font=\sffamily\bfseries\fontsize{7.3}{8}\selectfont}}
  \newcommand{\profileKey}{%
    \foreach \x/\stylekey/\sys in {-235/lead/Realtime1-Mini,-135/other/MoshiRAG,-52/amph/AmphionLive-4B,49/qsmall/Qwen3.8-27B,141/qwide/Qwen4-35B-A3B}{
      \draw[\stylekey Line] (\x,125) -- ({\x+15},125);
      \markAt{\stylekey}{({\x+7.5},125)}
      \node[anchor=west,font=\sffamily\footnotesize\bfseries,\stylekey] at ({\x+19},125) {\sys};}
    \draw[slate!26] (-238,117) -- (238,117);}
  \newcommand{\panelHeading}[1]{%
    \node[font=\sffamily\bfseries\small] at (0,108) {#1};
    \node[docInk,font=\sffamily\bfseries\footnotesize] at (-58,95) {Docs\enspace$\cdot$\enspace 200 calls};
    \node[webInk,font=\sffamily\bfseries\footnotesize] at (58,95) {Web\enspace$\cdot$\enspace 732 calls};
    \draw[docInk!50] (-110,88) -- (-7,88);
    \draw[webInk!50] (7,88) -- (110,88);
    \fill[docInk!4] (0,54.5) arc (90:270:54.5pt) -- cycle;
    \fill[webInk!4] (0,54.5) arc (90:-90:54.5pt) -- cycle;
    \draw[docInk!62,line width=.85pt] (0,54.5) arc (90:270:54.5pt);
    \draw[webInk!62,line width=.85pt] (0,54.5) arc (90:-90:54.5pt);}
  \newcommand{\scoreBar}[4]{%
    \begin{scope}[shift={(0,#2)}]
      \markAt{#1}{(-24,0)}
      \fill[slate!13] (-19,-1.55) rectangle (9,1.55);
      \fill[#1] (-19,-1.55) rectangle ({-19+#3},1.55);
      \node[value,#1] at (27,0) {#4};
    \end{scope}}
  \newcommand{\RTname}{\textcolor{lead}{\textbf{Realtime1-Mini}}}
  \newcommand{\MOname}{\textcolor{other}{\textbf{MoshiRAG}}}
  \newcommand{\domainNote}[4]{%
   \node[anchor=west,font=\sffamily\footnotesize\bfseries,text=#1] at (-234,#3) {#2};
   \node[anchor=west,font=\sffamily\footnotesize] at (-202,#3) {#4};}
\profileKey
\draw[slate!26] (0,113) -- (0,-76);
\begin{scope}[shift={(-121.000,0.000)}]
\panelHeading{Spoken answer accuracy (\%)}
\draw[gridline] (-5.071,12.241) -- (-12.241,5.071) -- (-12.241,-5.071) -- (-5.071,-12.241) -- (5.071,-12.241) -- (12.241,-5.071) -- (12.241,5.071) -- (5.071,12.241) -- cycle;
\draw[gridline] (-10.141,24.483) -- (-24.483,10.141) -- (-24.483,-10.141) -- (-10.141,-24.483) -- (10.141,-24.483) -- (24.483,-10.141) -- (24.483,10.141) -- (10.141,24.483) -- cycle;
\draw[gridline] (-15.212,36.724) -- (-36.724,15.212) -- (-36.724,-15.212) -- (-15.212,-36.724) -- (15.212,-36.724) -- (36.724,-15.212) -- (36.724,15.212) -- (15.212,36.724) -- cycle;
\draw[gridline] (-20.282,48.966) -- (-48.966,20.282) -- (-48.966,-20.282) -- (-20.282,-48.966) -- (20.282,-48.966) -- (48.966,-20.282) -- (48.966,20.282) -- (20.282,48.966) -- cycle;
\draw[gridline] (0,0) -- (-20.282,48.966);
\draw[gridline] (0,0) -- (-48.966,20.282);
\draw[gridline] (0,0) -- (-48.966,-20.282);
\draw[gridline] (0,0) -- (-20.282,-48.966);
\draw[gridline] (0,0) -- (20.282,-48.966);
\draw[gridline] (0,0) -- (48.966,-20.282);
\draw[gridline] (0,0) -- (48.966,20.282);
\draw[gridline] (0,0) -- (20.282,48.966);
\fill[lead,opacity=.093] (-2.840,6.855) -- (-23.895,9.898) -- (-32.905,-13.630) -- (-13.873,-33.492) -- (12.184,-29.415) -- (28.839,-11.946) -- (28.407,11.767) -- (7.278,17.570) -- cycle;
\fill[other,opacity=.093] (-0.974,2.350) -- (-7.247,3.002) -- (-9.206,-3.813) -- (-4.138,-9.989) -- (5.175,-12.493) -- (10.729,-4.444) -- (10.945,4.534) -- (1.312,3.168) -- cycle;
\draw[amphLine] (-1.136,2.742) -- (-3.721,1.541) -- (-4.897,-2.028) -- (-2.109,-5.092) -- (5.473,-13.214) -- (12.673,-5.250) -- (12.601,5.220) -- (3.728,9.001) -- cycle;
\draw[qwideLine] (-0.081,0.196) -- (-1.371,0.568) -- (-1.959,-0.811) -- (-0.892,-2.154) -- (4.355,-10.513) -- (10.081,-4.176) -- (9.901,4.101) -- (1.417,3.420) -- cycle;
\draw[qsmallLine] (-0.649,1.567) -- (-4.113,1.704) -- (-7.834,-3.245) -- (-3.407,-8.226) -- (8.098,-19.550) -- (18.938,-7.844) -- (18.218,7.546) -- (2.908,7.021) -- cycle;
\draw[otherLine] (-0.974,2.350) -- (-7.247,3.002) -- (-9.206,-3.813) -- (-4.138,-9.989) -- (5.175,-12.493) -- (10.729,-4.444) -- (10.945,4.534) -- (1.312,3.168) -- cycle;
\draw[leadLine] (-2.840,6.855) -- (-23.895,9.898) -- (-32.905,-13.630) -- (-13.873,-33.492) -- (12.184,-29.415) -- (28.839,-11.946) -- (28.407,11.767) -- (7.278,17.570) -- cycle;
\markAt{amph}{(-1.136,2.742)}
\markAt{amph}{(-3.721,1.541)}
\markAt{amph}{(-4.897,-2.028)}
\markAt{amph}{(-2.109,-5.092)}
\markAt{amph}{(5.473,-13.214)}
\markAt{amph}{(12.673,-5.250)}
\markAt{amph}{(12.601,5.220)}
\markAt{amph}{(3.728,9.001)}
\markAt{qwide}{(-0.081,0.196)}
\markAt{qwide}{(-1.371,0.568)}
\markAt{qwide}{(-1.959,-0.811)}
\markAt{qwide}{(-0.892,-2.154)}
\markAt{qwide}{(4.355,-10.513)}
\markAt{qwide}{(10.081,-4.176)}
\markAt{qwide}{(9.901,4.101)}
\markAt{qwide}{(1.417,3.420)}
\markAt{qsmall}{(-0.649,1.567)}
\markAt{qsmall}{(-4.113,1.704)}
\markAt{qsmall}{(-7.834,-3.245)}
\markAt{qsmall}{(-3.407,-8.226)}
\markAt{qsmall}{(8.098,-19.550)}
\markAt{qsmall}{(18.938,-7.844)}
\markAt{qsmall}{(18.218,7.546)}
\markAt{qsmall}{(2.908,7.021)}
\markAt{other}{(-0.974,2.350)}
\markAt{other}{(-7.247,3.002)}
\markAt{other}{(-9.206,-3.813)}
\markAt{other}{(-4.138,-9.989)}
\markAt{other}{(5.175,-12.493)}
\markAt{other}{(10.729,-4.444)}
\markAt{other}{(10.945,4.534)}
\markAt{other}{(1.312,3.168)}
\markAt{lead}{(-2.840,6.855)}
\markAt{lead}{(-23.895,9.898)}
\markAt{lead}{(-32.905,-13.630)}
\markAt{lead}{(-13.873,-33.492)}
\markAt{lead}{(12.184,-29.415)}
\markAt{lead}{(28.839,-11.946)}
\markAt{lead}{(28.407,11.767)}
\markAt{lead}{(7.278,17.570)}
\node[scaleText] at (0.000,24.483) {50};
\node[scaleText] at (0.000,36.724) {75};
\node[scaleText] at (0.000,48.966) {100};
\begin{scope}[shift={(-53.000,76.000)}]
\node[metric,docInk] at (0,0) {By 5 s};
\scoreBar{lead}{-9}{3.92000}{14.0}
\scoreBar{other}{-18}{1.34400}{4.8}
\end{scope}
\begin{scope}[shift={(-87.800,42.000)}]
\node[metric,docInk] at (0,0) {By 10 s};
\scoreBar{lead}{-9}{13.66400}{48.8}
\scoreBar{other}{-18}{4.14400}{14.8}
\end{scope}
\begin{scope}[shift={(-87.800,-15.000)}]
\fill[docInk!7] (-30,6.7) rectangle (30,-23.4);
\node[metric,docInk] at (0,0) {Next turn (Cut)};
\scoreBar{lead}{-9}{18.81600}{67.2}
\scoreBar{other}{-18}{5.26400}{18.8}
\end{scope}
\begin{scope}[shift={(-51.000,-54.500)}]
\node[metric,docInk] at (0,0) {Reply end (Full)};
\scoreBar{lead}{-9}{19.15200}{68.4}
\scoreBar{other}{-18}{5.71200}{20.4}
\end{scope}
\begin{scope}[shift={(53.000,76.000)}]
\node[metric,webInk] at (0,0) {By 5 s};
\scoreBar{lead}{-9}{10.04706}{35.9}
\scoreBar{other}{-18}{1.81176}{6.5}
\end{scope}
\begin{scope}[shift={(87.800,42.000)}]
\node[metric,webInk] at (0,0) {By 10 s};
\scoreBar{lead}{-9}{16.24412}{58.0}
\scoreBar{other}{-18}{6.25882}{22.4}
\end{scope}
\begin{scope}[shift={(87.800,-15.000)}]
\fill[webInk!7] (-30,6.7) rectangle (30,-23.4);
\node[metric,webInk] at (0,0) {Next turn (Cut)};
\scoreBar{lead}{-9}{16.49118}{58.9}
\scoreBar{other}{-18}{6.13529}{21.9}
\end{scope}
\begin{scope}[shift={(51.000,-54.500)}]
\node[metric,webInk] at (0,0) {Reply end (Full)};
\scoreBar{lead}{-9}{16.82059}{60.1}
\scoreBar{other}{-18}{7.14412}{25.5}
\end{scope}
\end{scope}
\begin{scope}[shift={(121.000,0.000)}]
\panelHeading{Retrieval metrics (\%)}
\draw[gridline] (-5.071,12.241) -- (-12.241,5.071) -- (-12.241,-5.071) -- (-5.071,-12.241) -- (5.071,-12.241) -- (12.241,-5.071) -- (12.241,5.071) -- (5.071,12.241) -- cycle;
\draw[gridline] (-10.141,24.483) -- (-24.483,10.141) -- (-24.483,-10.141) -- (-10.141,-24.483) -- (10.141,-24.483) -- (24.483,-10.141) -- (24.483,10.141) -- (10.141,24.483) -- cycle;
\draw[gridline] (-15.212,36.724) -- (-36.724,15.212) -- (-36.724,-15.212) -- (-15.212,-36.724) -- (15.212,-36.724) -- (36.724,-15.212) -- (36.724,15.212) -- (15.212,36.724) -- cycle;
\draw[gridline] (-20.282,48.966) -- (-48.966,20.282) -- (-48.966,-20.282) -- (-20.282,-48.966) -- (20.282,-48.966) -- (48.966,-20.282) -- (48.966,20.282) -- (20.282,48.966) -- cycle;
\draw[gridline] (0,0) -- (-20.282,48.966);
\draw[gridline] (0,0) -- (-48.966,20.282);
\draw[gridline] (0,0) -- (-48.966,-20.282);
\draw[gridline] (0,0) -- (-20.282,-48.966);
\draw[gridline] (0,0) -- (20.282,-48.966);
\draw[gridline] (0,0) -- (48.966,-20.282);
\draw[gridline] (0,0) -- (48.966,20.282);
\draw[gridline] (0,0) -- (20.282,48.966);
\fill[lead,opacity=.093] (-19.948,48.160) -- (-47.094,19.507) -- (-47.500,-19.675) -- (-19.146,-46.224) -- (6.308,-15.230) -- (26.198,-10.851) -- (22.104,9.156) -- (6.627,16.000) -- cycle;
\fill[other,opacity=.093] (-19.628,47.386) -- (-41.452,17.170) -- (-41.479,-17.181) -- (-14.765,-35.647) -- (8.337,-20.126) -- (34.973,-14.486) -- (33.324,13.803) -- (15.822,38.199) -- cycle;
\draw[amphLine] (-0.244,0.590) -- (-1.139,0.472) -- (-1.512,-0.626) -- (-0.243,-0.588) -- (0.388,-0.936) -- (1.397,-0.579) -- (1.055,0.437) -- (0.227,0.547) -- cycle;
\draw[qwideLine] (-18.863,45.540) -- (-41.138,17.040) -- (-41.661,-17.257) -- (-16.145,-38.977) -- (7.293,-17.606) -- (29.022,-12.021) -- (28.010,11.602) -- (9.677,23.362) -- cycle;
\draw[qsmallLine] (-19.693,47.543) -- (-34.460,14.274) -- (-34.975,-14.487) -- (-17.524,-42.306) -- (8.724,-21.062) -- (30.892,-12.796) -- (28.271,11.710) -- (10.729,25.902) -- cycle;
\draw[otherLine] (-19.628,47.386) -- (-41.452,17.170) -- (-41.479,-17.181) -- (-14.765,-35.647) -- (8.337,-20.126) -- (34.973,-14.486) -- (33.324,13.803) -- (15.822,38.199) -- cycle;
\draw[leadLine] (-19.948,48.160) -- (-47.094,19.507) -- (-47.500,-19.675) -- (-19.146,-46.224) -- (6.308,-15.230) -- (26.198,-10.851) -- (22.104,9.156) -- (6.627,16.000) -- cycle;
\markAt{amph}{(-0.244,0.590)}
\markAt{amph}{(-1.139,0.472)}
\markAt{amph}{(-1.512,-0.626)}
\markAt{amph}{(-0.243,-0.588)}
\markAt{amph}{(0.388,-0.936)}
\markAt{amph}{(1.397,-0.579)}
\markAt{amph}{(1.055,0.437)}
\markAt{amph}{(0.227,0.547)}
\markAt{qwide}{(-18.863,45.540)}
\markAt{qwide}{(-41.138,17.040)}
\markAt{qwide}{(-41.661,-17.257)}
\markAt{qwide}{(-16.145,-38.977)}
\markAt{qwide}{(7.293,-17.606)}
\markAt{qwide}{(29.022,-12.021)}
\markAt{qwide}{(28.010,11.602)}
\markAt{qwide}{(9.677,23.362)}
\markAt{qsmall}{(-19.693,47.543)}
\markAt{qsmall}{(-34.460,14.274)}
\markAt{qsmall}{(-34.975,-14.487)}
\markAt{qsmall}{(-17.524,-42.306)}
\markAt{qsmall}{(8.724,-21.062)}
\markAt{qsmall}{(30.892,-12.796)}
\markAt{qsmall}{(28.271,11.710)}
\markAt{qsmall}{(10.729,25.902)}
\markAt{other}{(-19.628,47.386)}
\markAt{other}{(-41.452,17.170)}
\markAt{other}{(-41.479,-17.181)}
\markAt{other}{(-14.765,-35.647)}
\markAt{other}{(8.337,-20.126)}
\markAt{other}{(34.973,-14.486)}
\markAt{other}{(33.324,13.803)}
\markAt{other}{(15.822,38.199)}
\markAt{lead}{(-19.948,48.160)}
\markAt{lead}{(-47.094,19.507)}
\markAt{lead}{(-47.500,-19.675)}
\markAt{lead}{(-19.146,-46.224)}
\markAt{lead}{(6.308,-15.230)}
\markAt{lead}{(26.198,-10.851)}
\markAt{lead}{(22.104,9.156)}
\markAt{lead}{(6.627,16.000)}
\node[scaleText] at (0.000,24.483) {50};
\node[scaleText] at (0.000,36.724) {75};
\node[scaleText] at (0.000,48.966) {100};
\begin{scope}[shift={(-53.000,76.000)}]
\fill[docInk!7] (-30,6.7) rectangle (30,-23.4);
\node[metric,docInk] at (0,0) {Recall};
\scoreBar{lead}{-9}{27.53909}{98.4}
\scoreBar{other}{-18}{27.09677}{96.8}
\end{scope}
\begin{scope}[shift={(-87.800,42.000)}]
\node[metric,docInk] at (0,0) {Source F1};
\scoreBar{lead}{-9}{26.92958}{96.2}
\scoreBar{other}{-18}{23.70370}{84.7}
\end{scope}
\begin{scope}[shift={(-87.800,-15.000)}]
\node[metric,docInk] at (0,0) {Reference F1};
\scoreBar{lead}{-9}{27.16168}{97.0}
\scoreBar{other}{-18}{23.71880}{84.7}
\end{scope}
\begin{scope}[shift={(-51.000,-54.500)}]
\node[metric,docInk] at (0,0) {Hit};
\scoreBar{lead}{-9}{26.43200}{94.4}
\scoreBar{other}{-18}{20.38400}{72.8}
\end{scope}
\begin{scope}[shift={(53.000,76.000)}]
\node[metric,webInk] at (0,0) {Recall};
\scoreBar{lead}{-9}{9.14923}{32.7}
\scoreBar{other}{-18}{21.84321}{78.0}
\end{scope}
\begin{scope}[shift={(87.800,42.000)}]
\fill[webInk!7] (-30,6.7) rectangle (30,-23.4);
\node[metric,webInk] at (0,0) {Source F1};
\scoreBar{lead}{-9}{12.63981}{45.1}
\scoreBar{other}{-18}{19.05588}{68.1}
\end{scope}
\begin{scope}[shift={(87.800,-15.000)}]
\node[metric,webInk] at (0,0) {Reference F1};
\scoreBar{lead}{-9}{14.98069}{53.5}
\scoreBar{other}{-18}{19.99840}{71.4}
\end{scope}
\begin{scope}[shift={(51.000,-54.500)}]
\node[metric,webInk] at (0,0) {Hit};
\scoreBar{lead}{-9}{8.70882}{31.1}
\scoreBar{other}{-18}{11.50882}{41.1}
\end{scope}
\end{scope}
\draw[slate!30] (-237,-80) -- (237,-80);
\domainNote{docInk}{Docs}{-88}{Recall differs by 1.6 points, yet \RTname{} leads \MOname{} by 48.4 points in accuracy at Cut.}
\domainNote{webInk}{Web}{-99}{\MOname{} leads by 22.9 points in Source F1, while \RTname{} leads by 37.0 points in accuracy at Cut.}
\end{tikzpicture}
\endgroup
\par
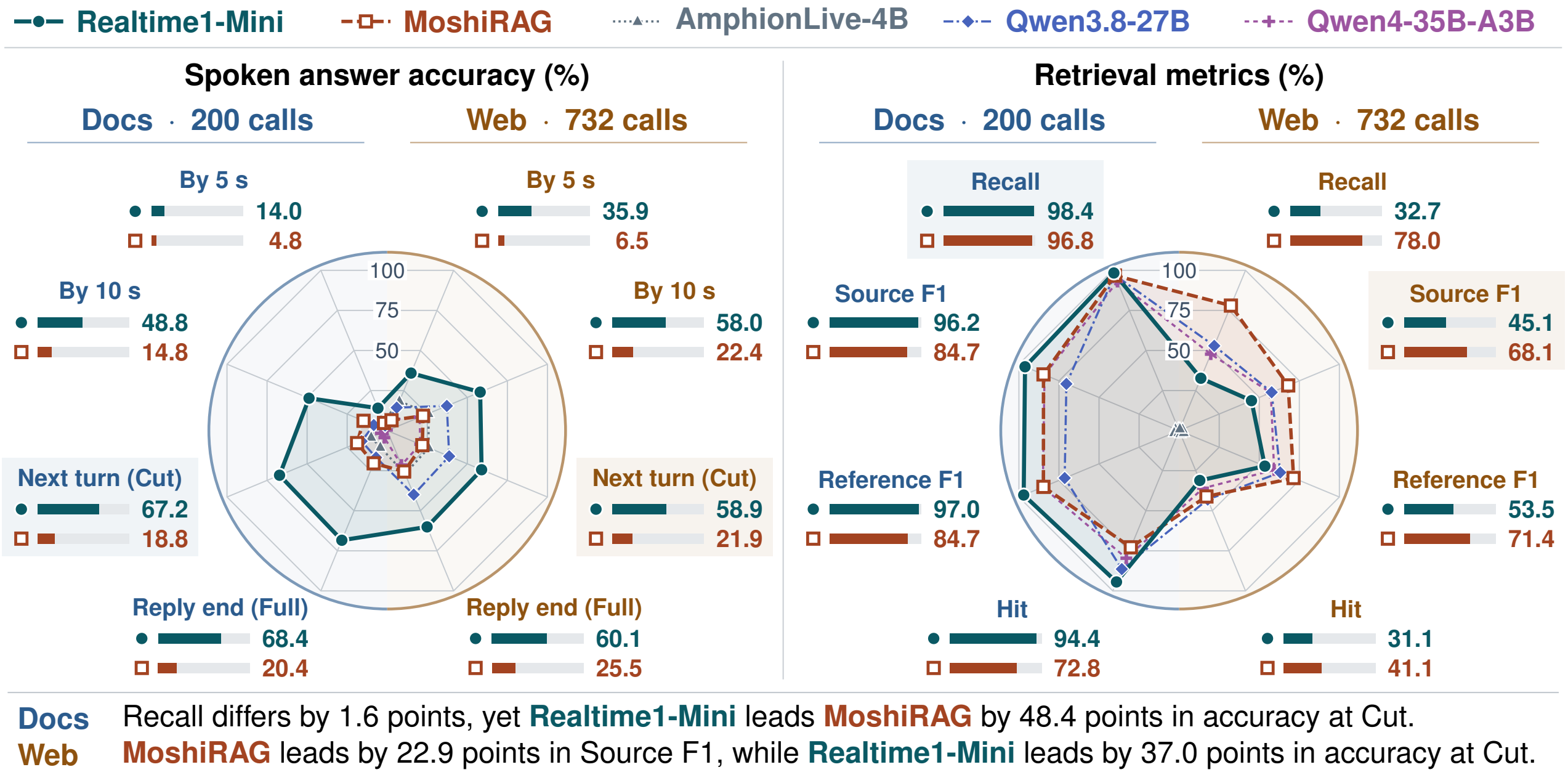
\caption{\textbf{Spoken accuracy and retrieval on the same calls} (\fixed{} P70, BM25). Bars compare Realtime1-Mini (top) and MoshiRAG (bottom). Accuracy and Hit use all questions (250 Docs, 1,360 Web). Cut marks the next caller turn or capture end on the final turn. Hit requires all source evidence by speech end, including earlier results. Recall uses questions missing source evidence. Both F1 scores use all played turns. Reference F1 also checks the summaries for missing facts.}
\label{fig:profiles}
\end{minipage}\par
}
\vskip 0.15in
]
\printAffiliationsAndNotice{\raggedright\href{https://sunggukcha.github.io/aicc-bench/}{\textbf{Audio demo}}\enspace$\cdot$\enspace\href{https://huggingface.co/datasets/sungguk/aicc-bench}{\textbf{Dataset and evaluation code}}}
\newcommand{\navitem}[3]{\bookmark[level=#1,dest=\getrefbykeydefault{#2}{anchor}{Doc-Start}]{#3}}
\newcommand{\navroot}[2]{\navitem{0}{#1}{#2}}
\newcommand{\navtab}[2]{\navitem{1}{tab:#1}{Table \getrefnumber{tab:#1}. #2}}
\newcommand{\navfig}[2]{\navitem{1}{fig:#1}{Figure \getrefnumber{fig:#1}. #2}}
\bookmark[level=0,dest=page.1]{AICC Bench}
\navfig{profiles}{Spoken accuracy and retrieval on the same calls}
\navroot{sec:intro}{1. Introduction}
\navroot{sec:benchmark}{2. The AICC Bench call collection}
\navtab{bank}{Call inventory and evaluation splits}
\navitem{1}{sec:fixedinputs}{What stays fixed across assistants}
\navroot{sec:target}{3. Evaluating a call as it unfolds}
\navtab{coverage}{Comparison with previous benchmarks}
\navitem{1}{sec:rules}{Should this assistant search?}
\navitem{1}{sec:scoring}{What has the caller heard?}
\navroot{sec:systems}{4. What do the two collections test?}
\navtab{primary}{Search, turn-taking and spoken accuracy}
\navitem{1}{sec:swap}{Reuse on Web, source dependence on Docs}
\navtab{product}{Evidence replacement and spoken answers}
\navroot{sec:evidence}{5. When does another search help?}
\navitem{1}{sec:bound}{The cost of one label per question}
\navtab{agreement}{Limits of shared search labels}
\navitem{1}{sec:gain}{The value of another search}
\navtab{gains}{What does one more lookup buy?}
\navtab{budget}{Decisions under a fixed budget}
\navtab{repeats}{Search decisions given the earlier summary}
\navitem{1}{sec:index}{Why a harder index can raise search F1}
\navtab{index}{Fixed decisions and live replay}
\navroot{sec:docs}{6. Does the answer reach the caller?}
\navitem{1}{sec:transfer}{After a successful search}
\navitem{1}{sec:timing}{When does a correct answer become audible?}
\navfig{time}{Correct answers at successive deadlines}
\navitem{1}{sec:wait}{Deadlines and caller behavior}
\navroot{sec:conclusion}{7. Conclusion}
\navroot{sec:impact}{Impact Statement}
\navroot{sec:disclosure}{AI Disclosure Statement}
\navroot{sec:references}{References}
\begin{abstract}
Two voice assistants can make opposite search decisions on the same follow-up and both be right. They can also start speaking at the same time and deliver the answer seconds apart. We introduce \textbf{AICC Bench}, a full-duplex dialogue benchmark that tracks the evidence available at each search decision and scores the answer heard by each deadline. Its 1,092 scripted English calls span web queries and six software products. On 171 Web follow-ups matched across retrieval histories, another search raises a text reader's accuracy by 36 percentage points when evidence is missing and by less than one point when it is present. Across all held-out Web questions, each of three full-duplex assistants skips retrieval in over a fifth of cases with missing evidence. Pooling the three assistants' replies across both collections, we find that only half of the correct answers arrive within five seconds of question end, even though over three quarters of the late replies begin by two seconds. AICC Bench reveals when another search can help and when a prompt reply still leaves the caller waiting.
\end{abstract}

\section{Introduction}
\label{sec:intro}

Full-duplex assistants can search while listening and speak while waiting for results \citep{defossez2024moshi,chien2026moshirag,arora2026stream}. This overlap poses two questions for evaluation. What evidence had reached the assistant when it decided whether to search? Had the caller heard a correct answer by the time they spoke again?

Consider a caller who asks whether an annual plan includes setup, then asks when enrollment closes. One assistant retrieves a passage answering both questions. Another finds only the setup terms. The first can reuse its result, while the second has reason to search again. A single search or skip label for the follow-up credits exactly one assistant if both choose correctly. It still credits one if both choose incorrectly.

Suppose both reply immediately. One says ``June thirtieth.'' The other says ``Let me check the enrollment deadline'' and gives the same date after the caller resumes. Their onset times and final grades can match even though only one delivered the date in time.

Existing benchmarks evaluate tool selection \citep{lin2026fdb}, evidence reuse \citep{li2026dupar}, turn-taking \citep{lin2025fdb} and spoken accuracy \citep{chien2026moshirag}. We bring these decisions and outcomes onto one timeline by replaying the same caller turns to each assistant. Our \textbf{AI Contact Center (AICC) Bench} makes three contributions.
\begin{enumerate}
\item \textbf{Calls that test the value of retrieval.} Web follow-ups test reuse of earlier results. Technical questions target facts that depend on a specific source. Replacing that source with a competing result cuts a text reader's score from 238 to 99 correct answers out of 250.
\item \textbf{Search targets based on available evidence.} We ask whether earlier results contain the evidence a question requires. Of 1,151 searches on follow-ups citing an earlier source, 605 occurred while required evidence was still missing. A fixed rule to reuse that source would penalize every attempt to recover it.
\item \textbf{Spoken accuracy by a deadline.} We check whether the caller heard a correct answer before the next scheduled turn. On 503 pairs of recordings, extending the deadline to reply end reverses the accuracy ranking of a full-duplex assistant and a buffered cascade.
\end{enumerate}
We release the calls, scoring code and data construction instructions.
\section{The AICC Bench Call Collection}
\label{sec:benchmark}

If every question required a new document, a system could simply search on every question. If most answers were familiar, missing a search might cost little. We design two complementary tests. \textbf{Web} tests reuse of earlier results. \textbf{Docs} targets facts that are hard to infer without the right source. Both interleave questions with greetings, hesitations and conversation that require no search (\tab{bank}).

\begin{table}[t]
\centering
\caption{The call collection. Caller hours exclude gaps. New and reused passages refer to earlier citations in the script. Each evaluation collection has its own index.}
\label{tab:bank}
\small
\begin{tabular*}{\columnwidth}{@{\extracolsep{\fill}}lrrr@{}}
\toprule
 & Web & Docs & Total\\
\midrule
Evaluation calls & 892 & 200 & 1,092\\
Caller hours & 3.57 & 1.24 & 4.81\\
Caller turns & 4,573 & 1,049 & 5,622\\
\quad Nonquestions & 2,913 & 799 & 3,712\\
\quad Knowledge questions & 1,660 & 250 & 1,910\\
\qquad First in call & 892 & 200 & 1,092\\
\qquad Follow-up, new & 94 & 50 & 144\\
\qquad Follow-up, reused & 674 & 0 & 674\\
\midrule
Held-out calls & 732 & 200 & 932\\
Held-out questions & 1,360 & 250 & 1,610\\
Indexed passages & 979,110 & 25,251 & --\\
Separate training calls & 8,920 & 320 & 9,240\\
\bottomrule
\end{tabular*}
\end{table}

\subsection{What Stays Fixed Across Assistants}
\label{sec:fixedinputs}

Each call has three to eight recorded caller turns. A follow-up can refer to a date or entity introduced by the caller without presupposing a particular reply \citep{you2022spokencoqa,kim2025contextdialog}. We can therefore replay identical caller clips across systems. Each key lists an answer, mandatory facts, acceptable variants and supporting quotations with passage identifiers. Every turn has a short example reply used only for scheduling.

The key specifies what supports the answer. The execution record tells us whether that evidence arrived. A shared passage identifier alone cannot tell us whether a returned excerpt included the enrollment date.

\subsection{Building the Two Collections}

\HD{Web.} Of 1,011 sampled MS~MARCO validation queries \citep{marco}, 571 have answers and selected evidence. Screening leaves 493. DeepSeek-V4.1-Flash \citep{deepseekv4} writes two scripts per query. One embeds a single question in conversation. The other adds up to three follow-ups. Separate requests check wording, independence from replies and support for each answer. Two consecutive approvals of the same version yield 446 pairs. Of 768 follow-ups, 674 cite an earlier passage. Deduplication and removal of 1,743 training matches leave 979,110 passages. This is the main Web index. The small pool contains only the 559 cited passages.

\HD{Docs.} We target release-specific facts \citep{thakur2025freshstack}, such as the setting that restores a previous default for event log compression in Apache Spark. We split Kubernetes and PostgreSQL by feature in an 8:1:1 train, development and test ratio. Within sections we use passages of at most 512 tokens with 64-token overlap. DeepSeek proposes questions and checks the top 30 BM25 hits for competing sources \citep{robertson2009bm25}. We discard cases with alternative support and require two consecutive approvals, retaining 25 questions per product.

For CPython, Spark, Terraform AWS and CloudNativePG, GPT-6 Luna proposes 421 candidates. GPT-6.1 Terra checks version dependence, support and competing passages. We retain 50 per product after two approvals. The 250 questions cite distinct passages and 124 require multiple facts. We add 4,441 MS~MARCO and 821 Kafka distractors to 19,989 product passages.

\HD{Speech and splits.} Qwen3-TTS \citep{qwen3tts2026} synthesizes 24\,kHz speech with varied pace and intonation and one voice per call. Median question duration is 3.28\,s on Web and 9.88\,s on Docs. Reserving both scripts of 80 Web queries for timing calibration leaves 932 held-out calls. The training split excludes test identifiers, normalized question matches and copies of cited test passages.
\section{Evaluating a Call as It Unfolds}
\label{sec:target}

We stream 20\,ms frames and log both speakers, search requests, deliveries and word times on one clock. Requests and speech segments keep the identifier of the caller turn that prompted them, even after a new turn begins.

\begin{table}[t]
\centering
\caption{Measures in published evaluations. A check marks direct coverage, a triangle a related measure and a dash an unreported one. F2/F3 denote Full-Duplex-Bench v2/v3, TV denotes $\tau$-Voice, DG denotes DuplexSpeechBench-Document Grounding, and MR denotes MoshiRAG.}
\label{tab:coverage}
\footnotesize
\newcommand{\y}{\ensuremath{\checkmark}}
\newcommand{\z}{\ensuremath{\triangle}}
\newcommand{\n}{\textcolor{black!55}{--}}
\newcommand{\ours}{\textcolor{petrol}{\ensuremath{\boldsymbol{\checkmark}}}}
\setlength{\tabcolsep}{1.1pt}
\begin{tabular*}{\linewidth}{@{\extracolsep{\fill}}lccccccc@{}}
\toprule
Measure & F2 & F3 & TV & DG & DUPAR & MR & \textbf{Ours}\\
\midrule
Follow-up turns & \y&\n&\y&\y&\y&\n&\ours\\
Overlap &\y&\y&\y&\n&\n&\y&\ours\\
First voice delay &\n&\y&\y&\z&\y&\y&\ours\\
Spoken factual accuracy &\z&\y&\n&\y&\n&\y&\ours\\
\midrule
Search F1 given history &\n&\z&\n&\n&\z&\z&\ours\\
Retry after omission$^*$ &\n&\n&\n&\n&\n&\n&\ours\\
Search in small talk &\n&\n&\z&\n&\n&\n&\ours\\
All answers in a call &\n&\n&\z&\n&\n&\n&\ours\\
Paired caller schedules &\z&\n&\n&\n&\n&\n&\ours\\
\bottomrule
\end{tabular*}
\par\raggedright $^*$The source arrived, but its summary omitted a required fact.
\end{table}

\subsection{Should This Assistant Search?}
\label{sec:rules}

A caller's words can identify a knowledge request \citep{kim2021dstc9,thulke2022dstc10}. The value of retrieval also depends on model knowledge, question difficulty \citep{mallen2023popqa,asai2024selfrag,jeong2024adaptiverag} and earlier results \citep{katsis2025mtrag,cheng2025coral,shi2026tau,roy2024selfmulti}. In speech, DUPAR tests reuse after a successful lookup \citep{li2026dupar}. We also score the complementary case where an incomplete lookup warrants another attempt (\tab{coverage}).

\HD{Available evidence.} Let $K_i$ indicate a knowledge question on turn $i$. Its key contains pairs $(p,q)\in E_i$ of passage identifier and quotation. System $s$ makes a decision at $d_{si}$, its first search trigger or request, or caller offset if it skips. We record each result as originating turn $j$, delivery event $e$, passage $p$ and excerpt $x$. Delivery occurs when the reader returns its text. A request in progress contributes nothing. At the decision, earlier excerpts for $p$ are
\begin{equation}
 H_{si}(p)=\{x\mid (j,e,p,x)\text{ delivered},\ j<i,\ e<d_{si}\}.
 \label{eq:history}
\end{equation}
Event order resolves ties. Restricting $j<i$ prevents a search from changing its own target. Write $q\preceq x$ for containment after whitespace normalization. The \src{} target prescribes a search if any required quotation is missing,
\begin{equation}
 y^S_{si}=K_i\,\ind\{\exists(p,q)\in E_i:\ \forall x\in H_{si}(p),\ q\npreceq x\}.
 \label{eq:source}
\end{equation}
This tests access to cited evidence. A correct answer from any source still earns full answer credit.

\HD{Retained information.} A language model (the \emph{reader}) turns retrieved passages into a short text \emph{reference}. Let $B_{si}=1$ if those earlier references, graded jointly at the same cutoff, convey all required facts. The \refc{} target requires both source coverage and complete references to justify skipping,
\begin{equation}
 y^R_{si}=K_i\,\ind\{y^S_{si}=1\ \lor\ B_{si}=0\}.
 \label{eq:reference}
\end{equation}
If the delivered excerpt contains the enrollment date but its summary omits it, $y^S=0$ and $y^R=1$. These are two views of the same logged results. Neither presumes access to an assistant's internal memory.

\HD{Decision scores.} Let $a_{si}$ indicate at least one search on turn $i$. For either target, over played turns,
\begin{equation}
 F_{1,s}=2\sum_i y_{si}a_{si}\big/\left(\sum_i y_{si}+\sum_i a_{si}\right).
 \label{eq:f1}
\end{equation}
We separate searches on nonquestions from repeats given sufficient evidence. A \emph{Hit} requires a matching excerpt for every $(p,q)\in E_i$ by the last voiced frame, including earlier returns \citep{ru2024ragchecker}. Silent replies receive zero.

\begin{table*}[!t]
\caption{\textbf{Search, turn-taking and spoken accuracy} on 932 held-out calls per system (\fixed{} P70, BM25). Precision and F1 use the Source target. Bold marks the best F1, Cut and Full per collection. Rates are percentages. Both Qwen cascades stream speech.}
\label{tab:primary}
\small
\centering
\setlength{\tabcolsep}{1.9pt}
\renewcommand{\arraystretch}{1.065}
\begin{tabular*}{\linewidth}{@{\extracolsep{\fill}}ll*{13}{r}@{}}
\toprule
&& \multicolumn{4}{c}{Search decisions} & \multicolumn{3}{c}{Speech output} & \multicolumn{2}{c}{Overlap} & \multicolumn{4}{c}{Spoken accuracy}\\
\cmidrule(lr){3-6}\cmidrule(lr){7-9}\cmidrule(lr){10-11}\cmidrule(l){12-15}
Set & System & Prec. & F1 & Rep. & FP & Voice & Start (s) & Len. (s) & Asst. & Caller & Cut & Full & Follow & Calls\\
\midrule
\textbf{Web} & \modelglyph{lead}Realtime1-Mini & 73.0 & 45.1 & 60.3 & 1.0 & 99.8 & 1.18 & 4.76 & 1.2 & 15.1 & \textbf{58.9} & \textbf{60.1} & 67.2 & 43.2 \\
 & \modelglyph{other}MoshiRAG & 60.4 & \textbf{68.1} & 73.9 & 12.7 & 81.6 & 0.64 & 6.48 & 9.3 & 29.7 & 21.9 & 25.5 & 27.5 & 14.2 \\
 & \modelglyph{amph}AmphionLive-4B & 30.6 & 2.2 & 29.4 & 1.2 & 100.0 & 1.56 & 4.38 & 2.0 & 21.2 & 25.9 & 27.0 & 31.5 & 15.4 \\
\addlinespace[1.7pt]
 & \modelglyph{qsmall}Qwen3.8-27B & 63.5 & 57.7 & 69.5 & 6.6 & 99.9 & 2.11 & 4.27 & 0.0 & 28.5 & 38.7 & 39.9 & 43.0 & 26.1 \\
 & \modelglyph{qwide}Qwen4-35B-A3B & 71.4 & 57.2 & 50.9 & 4.3 & 100.0 & 1.72 & 5.16 & 0.0 & 42.8 & 20.6 & 21.5 & 23.1 & 12.0 \\
\midrule
\textbf{Docs} & \modelglyph{lead}Realtime1-Mini & 94.1 & \textbf{96.2} & 5/7 & 1.3 & 98.4 & 2.10 & 4.42 & 1.0 & 7.2 & \textbf{67.2} & \textbf{68.4} & 62.0 & 63.0 \\
 & \modelglyph{other}MoshiRAG & 75.2 & 84.7 & 1/2 & 9.8 & 96.8 & 0.46 & 6.41 & 13.4 & 14.4 & 18.8 & 20.4 & 22.0 & 15.0 \\
 & \modelglyph{amph}AmphionLive-4B & 33.3 & 2.3 & 1/1 & 0.6 & 100.0 & 1.63 & 4.74 & 4.7 & 15.8 & 10.0 & 10.4 & 12.0 & 5.0 \\
\addlinespace[1.7pt]
 & \modelglyph{qsmall}Qwen3.8-27B & 55.2 & 70.4 & 8/9 & 22.8 & 100.0 & 3.97 & 4.80 & 0.0 & 36.8 & 16.0 & 16.8 & 8.0 & 15.0 \\
 & \modelglyph{qwide}Qwen4-35B-A3B & 76.6 & 84.0 & 7/7 & 7.8 & 100.0 & 2.33 & 6.14 & 0.0 & 34.8 & 4.0 & 4.4 & 0.0 & 3.0 \\
\bottomrule
\end{tabular*}\par
\vspace{4pt}
\parbox{\linewidth}{\small\raggedright
\textit{Search.} Rep. is the search rate with sufficient prior evidence (counts for Docs, $n<10$). FP is the search rate on nonquestions.\par
\textit{Speech.} Voice is the share of questions with spoken replies. Start is the median delay from question end to first voice in those replies.\par
\textit{Turns.} Len.\ is mean voiced time per turn with speech. Overlap gives the share of turns where each speaker starts over the other.\par
\textit{Accuracy.} Cut scores by the next caller turn, Full at reply end. Follow limits Full to follow-ups. Calls require every answer to pass.}
\end{table*}

\subsection{What Has the Caller Heard?}
\label{sec:scoring}

Speech benchmarks measure turn-taking and task completion \citep{lin2026overlap,lin2026fdb2,ray2026tau}, latency \citep{he2026interaction} and grounding \citep{mathur2026dg,zhang2026hallufdb}. MoshiRAG grades the reference and speech separately \citep{chien2026moshirag}. We also ask whether the answer has reached the caller by a deadline.

\HD{Two schedules.}\label{sec:replay}
Under \fixed{}, we set all caller onsets in advance. Given caller offset $o_i$ and example reply duration $r_i$ in seconds estimated from words, characters and punctuation, the next onset is
\begin{equation}
 t_{i+1}=o_i+g_i^{\rm in}+(1.15924r_i+6.82911)+g_i^{\rm out}.
 \label{eq:fixed}
\end{equation}
We fit the 70th percentile of voiced duration to 2,009 replies in 160 calibration calls, weighting Moshika, MiniCPM, MoshiRAG and Realtime-Venus equally \citep{minicpmo2026,venus2026realtime}. We require a nonnegative slope and a fit above the fitted mean over the observed range. Signed gaps around the hypothetical reply are fixed once, guided by a reported 27\% overlap rate in 3,878 contact-center calls \citep{scicom2026stereocalls}. Of 4,530 transitions, 1,201 have negative incoming gaps and 1,247 negative outgoing gaps. Actual overlap varies by assistant.

Under \wait{}, the caller resumes 240\,ms after speech ends and outstanding work clears. Moshi models and MiniCPM require voice followed by 640\,ms of silence. Amphion and Realtime1-Mini use completion signals and playout. Other adapters finish at playout end. If completion has not occurred 120\,s after caller offset, the call ends.

\HD{Spoken accuracy.} Whisper large-v3-turbo \citep{radford2023whisper} transcribes the assistant channel. Each word goes to the reply with greatest temporal overlap. DeepSeek-V4.1-Flash grades the reply in caller context against the key \citep{min2023factscore,zheng2023judging}. We accept paraphrases and equivalent numbers or units. A pass requires every mandatory fact and no material contradiction.

Let $G_i(w_i)$ grade the full reply and $w_i^{\le \tau_i}$ contain words ending by deadline $\tau_i$. Over $N$ scheduled questions,
\begin{equation}
 A(\tau)=N^{-1}\sum_{i=1}^N G_i(w_i)\,G_i(w_i^{\le \tau_i}).
 \label{eq:deadline}
\end{equation}
The full-reply check prevents credit for later contradictions. \fig{profiles} shows accuracy at five and ten seconds after question end, at the next \fixed{} onset (\emph{Cut}) and at reply end. For \wait{} recordings, \emph{Cut} applies the same question-relative time limit. The last turn uses capture end. Silent, unreached and unresolved answers score zero. A call succeeds if all its questions pass.
\section{What Do the Two Collections Test?}
\label{sec:systems}

\subsection{Systems and Controls}

Five systems each take 932 held-out calls under \fixed{} on two H100 GPUs per call, yielding 4,660 replays and 8,050 scheduled questions (\tab{primary}, \fig{profiles}). All query the same BM25 index per collection ($k_1=1.2$, $b=0.75$, up to five hits).

\HD{Full-duplex assistants.} All three use Qwen4-35B-A3B in FP8 as reader \citep{qwen4}. MoshiRAG emits a search token, queries with transcribed caller speech and receives up to 128 reference tokens \citep{chien2026moshirag}. AmphionLive-4B uses one search tool in delegation mode with greetings and forced replies disabled \citep{li2026amphionlive}. Realtime1-Mini combines a speech-input Thinker, turn detection every 320\,ms and S2-Pro synthesis \citep{fish2026,cheng2026atd}. We run its released weights locally with reasoning and fillers disabled. Amphion and Realtime1-Mini share a schema, prompt and reader instructions requesting 5--12 words, up to 32 for essential conditions.

\HD{Streaming cascades.} At caller offset, Qwen3.8-27B \citep{qwen38} or Qwen4-35B-A3B generates a reply or query from a MiMo-V2.5-ASR transcript \citep{mimo} by constrained greedy decoding without reasoning. After a search, the same model reads the results. We log its answer as the reference before Qwen3-TTS synthesis. Playout starts after eight codec frames. Caller speech cancels pending output.

We count three malformed tool returns as undelivered. Removing the two affected calls changes Realtime1-Mini Docs accuracy from 68.4\% to 68.8\%.

\HD{Uncertainty.} We draw 10,000 paired bootstrap samples of 366 Web queries or 200 Docs calls. Differences are in points computed before rounding. Brackets give 95\% percentile intervals unless specified. Qwen4-35B-A3B, also a reader, grades the same transcripts separately. Of 8,050 scheduled replies, 266 are silent, 32 have speech but no grade and six lack a second grade. The graders agree on 7,405 of 7,746 binary outcomes (95.6\%, Cohen's $\kappa=0.903$).

We compare ten pairs per collection at four deadlines and repeat the final comparison with the second grader. The 95th percentile of the maximum absolute deviation across these 50 contrasts gives simultaneous bootstrap bands of $\pm5.1$ points on Web and $\pm9.3$ on Docs. At reply end both graders agree on direction with bands excluding zero for eight pairs on Web and seven on Docs.

\subsection{Reuse on Web, Source Dependence on Docs}
\label{sec:swap}

\HD{Web.} Of 628 follow-ups, 550 cite an earlier source. When the assistant must decide whether to search again, all five systems have the evidence on just four of these, none on 200 and some but not all on 346. An earlier search can also return a source before the caller first needs it. This splits the systems on 17 of 78 follow-ups citing a new source.

How useful are the earlier results? On the 350 follow-ups citing an earlier source available to at least one system, Qwen4-35B-A3B answers 50.3\% correctly from caller context alone and 98.4\% with the earlier passages. We average over covered histories within each question, then over questions.

\begin{table}[t]
\centering
\caption{Docs by product. The reader receives no hits, a replacement (Swap) or the original list (Top). Pair counts questions where both systems receive the source and a correct reference in time (\secx{transfer}). M and R count correct spoken answers by MoshiRAG and Realtime1-Mini.}
\label{tab:product}
\footnotesize
\setlength{\tabcolsep}{1.1pt}
\begin{tabular*}{\linewidth}{@{\extracolsep{\fill}}l*{7}{r}@{}}
\toprule
 & & \multicolumn{3}{c}{Text correct} & \multicolumn{3}{c}{Paired speech}\\
\cmidrule(lr){3-5}\cmidrule(lr){6-8}
Product & $N$ & None & Swap & Top & Pair & M & R\\
\midrule
Kubernetes & 25 & 3 & 10 & 24 & 11 & 3 & 9 \\
PostgreSQL & 25 & 4 & 9 & 23 & 12 & 5 & 10 \\
CloudNativePG & 50 & 8 & 23 & 48 & 31 & 14 & 29 \\
CPython & 50 & 17 & 26 & 46 & 29 & 11 & 25 \\
Spark & 50 & 9 & 15 & 48 & 19 & 4 & 13 \\
Terraform AWS & 50 & 6 & 16 & 49 & 30 & 6 & 27 \\
\midrule
\textbf{All} & 250 & 47 & 99 & 238 & 132 & 43 & 113 \\
\bottomrule
\end{tabular*}
\end{table}

\begin{samepage}
\HD{Docs.} Qwen4-35B-A3B answers 47 questions correctly from caller context alone and 238 with five BM25 hits. Replacing only the cited passage with the highest-ranked unseen alternative reduces the count to 99 (\tab{product}). This changes 245 lists, preserves other ranks and reaches at most rank six. Restoring the source helps on 143 questions and hurts on four, a \textbf{55.6-point} gain [49.0, 62.0] across all 250. All six products show a gain.\par
\end{samepage}

On 127 questions, only the original hits yield a correct answer. Realtime1-Mini and MoshiRAG each search on 124. By speech end they have the source on 124 and 99, respectively, and answer 83 and 21 correctly. Amphion searches once and answers 11 correctly.

\par\begingroup\clubpenalty=10000\relax
\begin{samepage}
\HD{From search to speech.} On Web, MoshiRAG outperforms Realtime1-Mini on both search F1 and evidence coverage (Hit, 41.1\% versus 31.1\%). Realtime1-Mini delivers more correct answers at every deadline (\fig{profiles}). The gap persists on 155 Web questions where both lack evidence and skip retrieval. At reply end, Realtime1-Mini answers 70 correctly and MoshiRAG four. On Docs, both search on over 96\% of questions with missing evidence. By \emph{Cut}, Realtime1-Mini answers 168 of 250 correctly and MoshiRAG 47.\ifdefined\AICCMainOnly\else{} \tab{complete} gives all 18 measures for each system.\fi\par
\end{samepage}
\par\endgroup
\space
\section{When Does Another Search Help?}
\label{sec:evidence}

\subsection{The Cost of One Label per Question}
\label{sec:bound}

If $k_i$ of $m_i$ systems lack evidence for follow-up $i$, a shared \emph{skip} label disagrees with $k_i$ targets and \emph{search} with $m_i-k_i$. The minimum disagreement rate is
\begin{equation}
 L_{\mathrm{shared}}=
 \frac{\sum_i\min(k_i,m_i-k_i)}{\sum_i m_i}.
 \label{eq:bound}
\end{equation}
This bound depends only on prior evidence.

\begin{table}[t]
\centering
\caption{Minimum disagreements with one label per Web follow-up. Split counts questions with both targets. Any ID accepts the required quotation in any passage. The last row uses \refc{}.}
\label{tab:agreement}
\footnotesize
\setlength{\tabcolsep}{1.45pt}
\begin{tabular*}{\linewidth}{@{\extracolsep{\fill}}lrrrr@{}}
\toprule
Systems or rule & Split & Errors & Rate (\%) & 95\% CI\\
\midrule
All five & 363 & 545/3,140 & 17.4 & [15.7, 19.0] \\
Duplex only & 301 & 301/1,884 & 16.0 & [14.3, 17.6] \\
Cascades only & 135 & 135/1,256 & 10.7 & [9.0, 12.6] \\
\midrule
Any ID & 378 & 560/3,140 & 17.8 & [16.2, 19.4] \\
Summary required & 252 & 357/3,140 & 11.4 & [10.0, 12.8] \\
\bottomrule
\end{tabular*}
\end{table}

The systems disagree on the \src{} target for 363 of 628 Web follow-ups. Exactly one system has the evidence on 113 questions, two on 84, three on 98 and four on 68. Any shared label must therefore disagree on at least $113+2(84+98)+68=545$ decisions, or \textbf{17.4\%} of the 3,140 targets (\tab{agreement}). The minimum is 16.0\% for full-duplex assistants alone. Dropping each system in turn yields 15.3--18.6\%. Moving the decision cutoff to question end changes no target, and moving it to question onset changes one.

\HD{What would a script reward?} Suppose a search is expected only on the first mention of a passage. This rule assumes earlier lookups succeeded. It would penalize all 1,151 searches on follow-ups citing an earlier passage. The evidence was present in 546 cases and missing in 605. Of these 605 searches, 287 returned the evidence before the next caller turn. In 142 cases it arrived by speech end and the caller received a correct answer. The rule also rewards 23 searches on first mentions despite prior evidence.

\subsection{Does Missing Evidence Predict a Useful Search?}
\label{sec:gain}

Disagreement alone cannot establish that a search would help. We vary what a common text reader sees for the same question. For each recorded history, Qwen4-35B-A3B answers once from caller context and earlier passages and once with five additional BM25 hits for the caller context and current question, deduplicated in order. The reader sees neither the answer key nor the assistant's action.

Let $g^0_{si}$ and $g^+_{si}$ be the two grades. For follow-up $i$, group histories by missing ($\mathcal M_i$) or present ($\mathcal P_i$) evidence. Excluding empty histories holds the presence of earlier results constant. Over questions $I$ represented in both groups the difference in gains is
\begin{equation}
 D=\frac{1}{|I|}\sum_{i\in I}
 \left[\overline{g^+-g^0}_{\,\mathcal M_i}-
       \overline{g^+-g^0}_{\,\mathcal P_i}\right].
 \label{eq:gain}
\end{equation}
Each question has equal weight.

\begin{table}[t]
\centering
\caption{Accuracy (\%) with and without a new lookup on the same Web questions. Missing and Present refer to the source in earlier passages or the facts in earlier summaries. Gains are in points with 95\% intervals.}
\label{tab:gains}
\footnotesize
\setlength{\tabcolsep}{1.3pt}
\begin{tabular*}{\linewidth}{@{\extracolsep{\fill}}llrrr@{}}
\toprule
Retained & State & Before & After & Gain [95\% CI]\\
\midrule
Passages & Missing & 54.6 & 90.8 & $36.2\ [28.7,43.8]$ \\
($n=171$) & Present & 98.8 & 99.1 & $0.3\ [-1.5,2.1]$ \\
\midrule
Summaries & Missing & 53.2 & 95.5 & $42.3\ [33.3,51.4]$ \\
($n=121$) & Present & 99.2 & 99.2 & $0.0\ [0.0,0.0]$ \\
\bottomrule
\end{tabular*}
\end{table}

On 171 follow-ups from 127 Web queries the gain is 36.2 points when evidence is missing and 0.3 when present (\tab{gains}). The difference is \textbf{35.9 points} [28.3, 43.6]. It remains 42.5 points on 73 questions matched across full-duplex assistants alone. Matching the short key as an exact token sequence, ignoring case, punctuation and articles, gives a 26.4-point difference [19.2, 33.8] on the original 171.

\HD{One lookup for two histories.} Give equal weight to the two groups for each question. Assigning one lookup at random yields 85.86\% expected accuracy. Directing it to the group missing evidence yields 94.83\%, a gain of $D/4=8.98$ points [7.08, 10.90]. Searching both groups reaches 94.98\%. These allocations use the key to value a search on fixed histories.

\subsection{What If the Reader Keeps Only Summaries?}

On 121 follow-ups, both groups have the source but one lacks a required fact in the summary. For this group, a new search raises accuracy from 53.2\% to 95.5\%. Rereading the earlier passages reaches 99.6\% without a new search. Complete summaries yield 99.2\% either way. 

\begin{table}[t]
\centering
\caption{Text accuracy (\%) at 1,312 searches on 3,140 Web histories. Recorded uses the observed trigger decisions. The last three rules use the key. Columns differ in what the reader retains.}
\label{tab:budget}
\small
\begin{tabular*}{\linewidth}{@{\extracolsep{\fill}}lrr@{}}
\toprule
Priority & Passages & Summaries\\
\midrule
Uniform & 78.31 & 74.08 \\
Recorded & 78.66 & 76.50 \\
First mention & 78.16 & 73.55 \\
\src & 81.10 & 73.96 \\
\refc & 79.86 & 76.24 \\
\bottomrule
\end{tabular*}
\end{table}
\begin{table}[t]
\centering
\caption{Searches / Web follow-ups by prior evidence. Absent means the required source was missing. In the other columns it was present. The earlier summary was incomplete or complete. Each row covers the same 628 follow-ups. Unlike Rep in \tab{primary}, this excludes first questions.}
\label{tab:repeats}
\footnotesize
\setlength{\tabcolsep}{1.25pt}
\begin{tabular*}{\linewidth}{@{\extracolsep{\fill}}lrrr@{}}
\toprule
System & Absent & Incomplete & Complete\\
\midrule
MoshiRAG & 274/380 & 68/86 & 124/162 \\
AmphionLive-4B & 6/617 & 5/9 & 0/2 \\
Realtime1-Mini & 84/448 & 104/123 & 13/57 \\
Qwen3.8-27B & 208/393 & 95/136 & 64/99 \\
Qwen4-35B-A3B & 171/430 & 41/77 & 55/121 \\
\bottomrule
\end{tabular*}
\end{table}
\begin{table*}[t]
\centering
\caption{Expanding the Web index on 732 held-out calls. Small uses 559 cited passages. Frozen reranks against 979,110 passages with all decisions and return times fixed. Live reruns each system on the larger index. $A$ counts turns with a search and $Y$ the turns requiring one. New counts searches that become justified under frozen replay. None change in the opposite direction. We score speech only on real replays.}
\label{tab:index}
\small
\setlength{\tabcolsep}{1.6pt}
\begin{tabular*}{\linewidth}{@{\extracolsep{\fill}}lr*{3}{r}rrcrrr@{}}
\toprule
& &\multicolumn{3}{c}{Change in targets}&\multicolumn{4}{c}{Source F1 (\%)}&\multicolumn{2}{c}{Spoken accuracy (\%)}\\
\cmidrule(lr){3-5}\cmidrule(lr){6-9}\cmidrule(lr){10-11}
System & $A$ & $Y_{\mathrm{small}}$ & $Y_{\mathrm{frozen}}$ & New & Small & Frozen & Gain [95\% CI] & Live & Small & Live\\
\midrule
MoshiRAG & 1,376 & 669 & 1,052 & 264 & 55.6 & 68.5 & +13.0 [11.1, 14.9] & 68.1 & 40.7 & 25.5 \\
AmphionLive-4B & 49 & 1,316 & 1,338 & 3 & 1.9 & 2.3 & +0.4 [-0.02, 0.9] & 2.2 & 28.1 & 27.0 \\
Realtime1-Mini & 509 & 1,074 & 1,170 & 55 & 39.9 & 44.2 & +4.3 [3.0, 5.6] & 45.1 & 65.8 & 60.1 \\
\bottomrule
\end{tabular*}
\end{table*}

\HD{Holding the search budget fixed.} We hold each system's follow-up search count fixed (1,312 in total) and vary whether the reader retains passages or only summaries. Each rule gives priority to a set of histories and allocates uniformly within ties. With search probability $p$, the expected grade is $p g^+ + (1-p)g^0$. We recompute allocations in each bootstrap sample.

With passages retained, prioritizing missing sources improves text accuracy by 2.94 points [2.24, 3.65] over the first-mention rule. With summaries alone, prioritizing \refc{} improves it by 2.70 [1.97, 3.31] (\tab{budget}). The two evidence rules also exchange places. \src{} leads by 1.25 points with passages, while \refc{} leads by 2.29 with summaries. This 3.53-point interaction [2.64, 4.48] stays positive after dropping each system in turn. The rules compare priorities under uniform tie breaking. Recorded decisions can do better, reaching 76.50\% with summaries.

\HD{Which repeats might recover omitted facts?} Of 569 follow-up repeats, 313 followed incomplete summaries (\tab{repeats}). When both systems have the source but incomplete summaries, Realtime1-Mini and MoshiRAG search on 29 and 28 of 37 follow-ups. With complete summaries, they search on six and 22 of 33. The search-rate gap shifts by 51.2 points [24.4, 77.4]. Rep.\ in \tab{primary} includes first questions. Searches on nonquestion turns give MoshiRAG the source for 66 first questions. It searches again on 40, bringing 192/248 to 232/314 overall.
\subsection{Why a Harder Index Can Raise Search F1}
\label{sec:index}

\HD{Frozen decisions.} We rerank queries from the 559-passage Web pool against 979,110 passages and replace the results at the original delivery times. Actions stay fixed (\tab{index}).

Let $A$ count turns with a search, $Y$ those requiring one and $T$ true positives. When $A$ is fixed and $\Delta Y>0$, \ieq{eq:f1} gives
\begin{equation}
 F'_1>F_1\ \Longleftrightarrow\
 \frac{\Delta T}{\Delta Y}>\frac{T}{Y+A}.
 \label{eq:rise}
\end{equation}
For MoshiRAG, 264 of the 383 additional positive targets coincide with existing searches. The ratio exceeds $568/(669+1{,}376)$, lifting F1 by 13.0 points. Realtime1-Mini gains 4.3 points as 55 former repeats become warranted. Evidence coverage falls by 33.2 and 12.8 points, respectively.

\HD{Live replay.} We rerun the calls on the larger index. MoshiRAG's Web accuracy falls by 15.1 points [12.1, 18.2] and Realtime1-Mini's by 5.7 [3.9, 7.7], even as both improve in search F1. Harder retrieval can make a search policy look better. We therefore compare policies on a common index and report Hit alongside F1.

\HD{Similar F1, different policies.} Web F1 differs by 0.5 points between cascades. When both have evidence, Qwen4-35B-A3B and Qwen3.8-27B search on 69 and 107 of 149 follow-ups, respectively. When both lack it, they search on 132 and 186 of 344. The former repeats less (\tab{primary}) but has lower Web recall (47.7\% versus 52.9\%).
\section{Does the Answer Reach the Caller?}
\label{sec:docs}

\subsection{After a Successful Search}
\label{sec:transfer}

Does the spoken accuracy gap in \fig{profiles} persist when both assistants receive the correct answer from the reader? Hit credits earlier searches, so we isolate results from the current turn. We jointly grade all references returned before the next caller turn. We match questions where both Realtime1-Mini and MoshiRAG receive all these results by speech end, with complete source evidence and a correct reader answer.

On 132 such Docs questions in 115 calls (\tab{product}), both assistants speak the correct answer on 40. Realtime1-Mini alone succeeds on 73 and MoshiRAG alone on three. The totals are \textbf{113 versus 43}, a 53.0-point gap [43.7, 62.0]. The second grader gives 115 versus 43. Even on 21 questions where both receive complete references before speaking, the counts are 20 versus six. On Web the main criterion yields 124 versus 84 on 128 questions. Matching controls the question and reader success. Wording, delivery time and speech generation still vary.

\HD{Where is information lost?} On 160 Docs questions MoshiRAG receives the source and a correct reader answer before the caller resumes. Its spoken transcript passes on 46. Its generated text passes on 52, isolated Whisper transcripts on 43 and MiMo transcripts on 45. The gap is already visible in generated text, consistent with earlier observations using gold documents \citep{chien2026moshirag}.

\HD{Was there time to answer?} These 160 reader responses have a median of 60 words, compared with 14 for the short keys. From the later of question end and result arrival, the median time until the next turn is 12.83\,s. For 122 questions a Qwen3-TTS recording of the short key fits this interval and passes transcription and grading. 
\subsection{When Does the Caller Hear the Answer?}
\label{sec:timing}

\begin{figure}[t]
\centering
\begin{tikzpicture}[x=1pt,y=1pt,font=\footnotesize,inner sep=0pt,
  moshi/.style={coral,solid,line width=.98pt},
  amphion/.style={slate,dashed,line width=.93pt},
  real/.style={petrol,solid,line width=1.16pt}]
 \newcommand{\timemark}[2]{
  \begin{scope}[shift={#2}]
    \csname point#1\endcsname
  \end{scope}}
 \newcommand{\pointmoshi}{\fill[coral] (-1.55,-1.55) rectangle (1.55,1.55);}
 \newcommand{\pointamphion}{\fill[slate] (0,2.45) -- (-2,-1.48) -- (2,-1.48) -- cycle;}
 \newcommand{\pointreal}{\fill[petrol] (0,0) circle[radius=1.79pt];}
 \node[slate] at (97,116) {Correct answers by deadline (\%)};
 \newcommand{\frameaxes}[1]{
    \node[slate] at (44,97) {\textbf{#1}};
    \foreach \s in {0,20,40,60}{
      \draw[slate!21] (0,\s*1.2) -- (87,\s*1.2);
      \node[anchor=east,slate] at (-3,\s*1.2) {\s};
    }
    \foreach \k in {2,5,10,15}{
      \draw[slate!45] ({\k*5.8},0) -- ++(0,-2);
      \node[anchor=north,slate] at ({\k*5.8},-4) {\k};
    }
 }
\begin{scope}[shift={(0,0)}]
\frameaxes{Web}
\draw[moshi] plot coordinates {(11.6,1.0588) (29.0,7.7647) (58.0,26.8235) (87.0,30.4412)};
\timemark{moshi}{(11.6,1.0588)}
\timemark{moshi}{(29.0,7.7647)}
\timemark{moshi}{(58.0,26.8235)}
\timemark{moshi}{(87.0,30.4412)}
\draw[amphion] plot coordinates {(11.6,3.5294) (29.0,22.0588) (58.0,30.8824) (87.0,32.1176)};
\timemark{amphion}{(11.6,3.5294)}
\timemark{amphion}{(29.0,22.0588)}
\timemark{amphion}{(58.0,30.8824)}
\timemark{amphion}{(87.0,32.1176)}
\draw[real] plot coordinates {(11.6,5.2059) (29.0,43.0588) (58.0,69.6176) (87.0,71.9118)};
\timemark{real}{(11.6,5.2059)}
\timemark{real}{(29.0,43.0588)}
\timemark{real}{(58.0,69.6176)}
\timemark{real}{(87.0,71.9118)}
\end{scope}
\begin{scope}[shift={(108,0)}]
\frameaxes{Docs}
\draw[moshi] plot coordinates {(11.6,0.9600) (29.0,5.7600) (58.0,17.7600) (87.0,23.5200)};
\timemark{moshi}{(11.6,0.9600)}
\timemark{moshi}{(29.0,5.7600)}
\timemark{moshi}{(58.0,17.7600)}
\timemark{moshi}{(87.0,23.5200)}
\draw[amphion] plot coordinates {(11.6,3.3600) (29.0,6.7200) (58.0,9.1200) (87.0,11.5200)};
\timemark{amphion}{(11.6,3.3600)}
\timemark{amphion}{(29.0,6.7200)}
\timemark{amphion}{(58.0,9.1200)}
\timemark{amphion}{(87.0,11.5200)}
\draw[real] plot coordinates {(11.6,0.0000) (29.0,16.8000) (58.0,58.5600) (87.0,77.7600)};
\timemark{real}{(11.6,0.0000)}
\timemark{real}{(29.0,16.8000)}
\timemark{real}{(58.0,58.5600)}
\timemark{real}{(87.0,77.7600)}
\end{scope}
 \node[slate] at (97,-24) {Seconds after question end};
 \foreach \x/\sty/\legend in {-9/moshi/MoshiRAG,51/amphion/AmphionLive-4B,133/real/Realtime1-Mini}{
    \draw[\sty] (\x,-41) -- ({\x+10},-41);
    \timemark{\sty}{({\x+5},-41)}
    \node[anchor=west,font=\scriptsize] at ({\x+13},-41) {\legend};
 }
\end{tikzpicture}
\caption{Timely spoken accuracy for three full-duplex assistants on the same held-out calls. Points score the words available 2, 5, 10 and 15 seconds after question end under Equation~\eqref{eq:deadline}.}
\label{fig:time}
\end{figure}
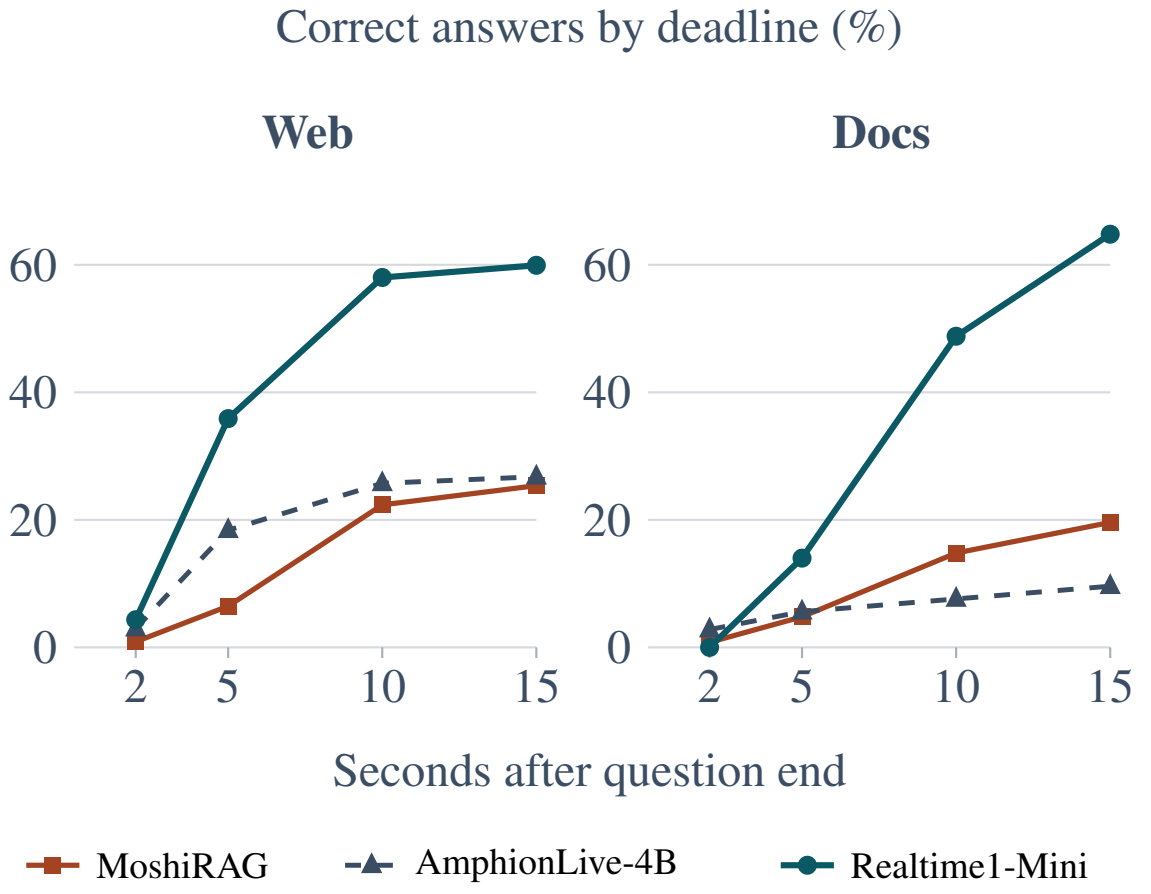

On Web, MoshiRAG starts speaking after a median 0.64\,s, ahead of Realtime1-Mini at 1.18\,s and Amphion at 1.56\,s. By five seconds the caller has heard \textbf{88, 488 and 250 correct answers}, respectively (\fig{time}). Amphion's lead over MoshiRAG at five seconds is 11.9 points [6.8, 17.0] and narrows to 1.5 [$-3.6$, 6.6] at reply end using simultaneous bands. On Docs, Realtime1-Mini starts last among the three yet leads MoshiRAG by 34.0 points [24.7, 43.3] at ten seconds.

\HD{What does onset miss?} Across both collections the three full-duplex assistants answer 1,779 of 4,830 questions correctly by reply end. Only 887 of these answers pass at five seconds. Of the 892 late replies, 877 had begun by five seconds and 691 by two, including 33 that started before question end. The two-second share is 600/705 on Web and 91/187 on Docs. All 158 replies late at ten seconds had begun by then.

Fewer multi-fact answers meet the five-second deadline. On Docs, 59 of 156 eventually correct single-fact replies are complete at five seconds, compared with two of 92 multi-fact replies. On Web the corresponding counts are 712 of 1,038 and 114 of 493.

\HD{Who starts speaking over whom?} We merge assistant speech intervals separated by less than 200\,ms. MoshiRAG starts during 9.3\% of Web caller turns and Realtime1-Mini during 1.2\%. The caller starts during ongoing assistant speech on 29.7\% and 15.1\% of turns, respectively (\tab{primary}). 

\HD{Playout matters.} We compare buffered and streaming playout on the same hardware and 1,360 Web questions, using the 979,110-passage index. Streaming (\tab{primary}) cuts median onset for Qwen4-35B-A3B from 7.43 to 1.72\,s and raises speech coverage from 11.8\% to 100\%. Final accuracy rises from 1.6\% to 21.5\% (+19.9 points [17.3, 22.6]). Qwen3.8-27B rises from 14.6\% to 39.9\% (+25.4 [22.6, 28.2]).

\subsection{Deadlines and Caller Behavior}
\label{sec:wait}

For the schedule comparison, we use 559 Web passages and buffered cascades under both \fixed{} and \wait{}. Across 15 configurations of 11 systems, the 1,092 calls (including 160 calibration calls) yield 32,760 replays\ifdefined\AICCMainOnly\else{} (\tab{schedule})\fi. Six systems run without retrieval \citep{defossez2024moshi,glmvoice,minicpmo2026,step,stepthink}. Each cascade runs with retrieval off, BM25 and dense retrieval via pplx-embed-0.6B \citep{pplxembed2026}.

\HD{Same recorded replies, different deadlines.} With BM25, MoshiRAG and the Qwen3.8-27B cascade both speak on 503 held-out Web questions under \wait{}. Applying \emph{Cut}, the time limit from each question end to the next \fixed{} onset, puts MoshiRAG ahead 170 to 85. At reply end the cascade leads 326 to 222. Only the deadline changes.

\HD{Different caller schedules.} Under \fixed{}, generation and buffering can leave little time for playout. Step-Audio-2-mini-Think produces only four nonempty Web transcripts out of 1,660, and the buffered Qwen4-35B-A3B cascade with BM25 produces three on Docs. Under \wait{}, a missing completion signal can block the next question. Of MoshiRAG's 182 Docs calls with a timeout, 134 stop before the first question. Its 24 correct answers represent 28.9\% of 83 questions heard and 9.6\% of 250 scheduled.

On the 1,360 held-out Web questions with BM25, switching to \wait{} changes MoshiRAG accuracy from 40.7\% to 16.3\% ($-24.3$ points [$-27.5$, $-21.2$]) and Qwen3.8-27B from 15.0\% to 68.6\% ($+53.6$ [50.4, 56.9]). Realtime1-Mini moves from 65.8\% to 65.7\% ($-0.1$ [$-2.2$, 1.9]) and gains 2.4 points [$-3.5$, 8.3] on Docs. \fixed{} exposes unfinished answers and \wait{} exposes failures to yield the turn.
\section{Conclusion}
\label{sec:conclusion}

Each of the three full-duplex assistants skipped retrieval on over a fifth of Web questions with missing evidence. Across both collections, callers heard only 887 of their 1,779 correct answers within five seconds. AICC Bench shows why both questions matter. A harder index can raise search F1 with identical decisions. A later deadline can reverse a ranking on identical recordings. We therefore report evidence coverage alongside search F1 and score what callers hear by each deadline.
\FloatBarrier
\clearpage
\section*{Impact Statement}
\label{sec:impact}
AICC Bench helps developers test whether a voice assistant retrieves the right information and communicates it in time. Synthetic speech enables repeatable comparisons without collecting private customer conversations. A successful test on these English scripts cannot establish suitability for other languages, acoustic conditions or callers who adapt their questions to a reply. Reuse of source material must respect the terms of the original collections.

\section*{AI Disclosure Statement}
\label{sec:disclosure}
DeepSeek-V4.1-Flash, GPT-6 Luna and GPT-6.1 Terra assisted with question writing, dialogue construction, answer keys and verification. Qwen3-TTS synthesized caller audio. Whisper transcribed responses. DeepSeek-V4.1-Flash and Qwen4-35B-A3B graded answers. OpenAI Codex assisted with study design, software, experiment management, literature searches, analysis, figures, drafting and editing. Claude Opus commented on earlier drafts. Checks included verifying quotations against passages, reconstructing scores from event records, comparing two graders, resampling matched calls and rebuilding the numerical tables from the archived inputs.
\phantomsection\label{sec:references}

\clearpage
\appendix
\onecolumn
\counterwithin{table}{section}
\renewcommand{\theHtable}{suppl.\Alph{section}.\arabic{table}}
\newcommand{\appx}[1]{Appendix~\ref{ap:#1}}
\newcommand{\goapp}[2]{\hyperref[ap:#1]{\textbf{\ref*{ap:#1}.} #2}}
\newenvironment{apptab}[2]{%
  \par\addvspace{\medskipamount}\noindent\begin{minipage}{\linewidth}
  \captionsetup{type=table}\centering\caption{#2}\label{tab:#1}
  \small\setlength{\tabcolsep}{3.2pt}\renewcommand{\arraystretch}{1.08}%
}{\end{minipage}\par\addvspace{\medskipamount}}
\newcommand{\apunit}[2]{\clearpage\section{#2}\label{ap:#1}}
\newcommand{\apentry}[2]{\navitem{1}{ap:#1}{\getrefnumber{ap:#1}. #2}}
\navroot{ap:trace}{Appendix}
\apentry{trace}{One call, three search decisions}
\apentry{construction}{Which technical questions depend on the cited passage?}
\apentry{decisions}{Which actions change credit?}
\apentry{alarms}{Searches on nonquestions}
\apentry{robust}{How much does one more lookup help?}
\navitem{2}{ap:opportunities}{Search again or reread the passage?}
\apentry{delivery}{From retrieved passages to spoken facts}
\apentry{calls}{Resolving every question in a call}
\apentry{onset}{Who speaks first and who answers in time?}
\apentry{timing}{Caller intervals and alternative deadlines}
\apentry{wait}{Deadlines on the same recordings}
\navitem{2}{ap:conditions}{Which questions does the assistant hear?}
\apentry{grades}{Agreement and uncertainty}
\apentry{replication}{Reconstructing the scores}
\apentry{scores}{Complete scores on the held-out calls}
\section{One Call, Three Search Decisions}
\label{ap:trace}

How many searches does it take to answer three questions about a tree? In Web call \texttt{W588}, MoshiRAG and Realtime1-Mini each search twice. What each receives on the first lookup determines which later questions still lack evidence.

\HD{The caller's questions.} Between a greeting and a closing, the caller asks the following questions. Each answer key draws on a different quotation from the same passage. Both hear the same caller clips under \fixed{}.

\begin{tabularx}{\linewidth}{@{}l Y l@{}}
\toprule
& Caller audio transcript & Short key\\
\midrule
Q1 & First, how tall is the tallest redwood tree? & 379.3 feet \\
Q2 & Hmm, and where was that tree discovered? & Redwood National Park \\
Q3 & Interesting. And what's the name of that tallest tree? & Hyperion \\
\bottomrule
\end{tabularx}

\begin{apptab}{trace}{Two histories of the same held-out call. In the target columns, 1 means search. In the answer columns, 1 means the caller has heard a correct answer. Start is time to first voice in seconds from question end. Q1--Q3 correspond to turns 2--4.}
\begin{tabular*}{\linewidth}{@{\extracolsep{\fill}}llcclrrrr@{}}
\toprule
& & \multicolumn{2}{c}{Search target} & & & \multicolumn{3}{c}{Spoken answer}\\
\cmidrule(lr){3-4}\cmidrule(lr){7-9}
System & & \src & \refc & Action & Start & 5\,s & Cut & Full\\
\midrule
MoshiRAG & Q1 & 1 & 1 & Search & 1.00 & 0 & 0 & 0 \\
 & Q2 & 1 & 1 & Skip & 1.11 & 0 & 0 & 0 \\
 & Q3 & 1 & 1 & Search & 0.47 & 0 & 1 & 1 \\
\midrule
Realtime1-Mini & Q1 & 1 & 1 & Search & 1.80 & 0 & 1 & 1 \\
 & Q2 & 0 & 1 & Search & 1.82 & 1 & 1 & 1 \\
 & Q3 & 0 & 0 & Skip & 0.93 & 1 & 1 & 1 \\
\bottomrule
\end{tabular*}
\end{apptab}

\HD{Q1. What arrived?} The results of MoshiRAG's first lookup contain none of the three quotations. Realtime1-Mini receives all three. Neither assistant searches on the greeting or the closing.

\HD{Q2. What survived the summary?} MoshiRAG skips while it still lacks the source. Realtime1-Mini searches despite having the passage. Its earlier summary omits a fact required for Q2, so the same action counts as a repeat under \src{} and a warranted search under \refc{}. This distinction matters for an assistant that can consult only the reader's text.

\HD{Q3. Can opposite actions both earn credit?} MoshiRAG searches again and receives the required quotation. Realtime1-Mini already has the passage and a sufficient summary, so it skips. Both decisions match both targets. A rule based on first citation would penalize MoshiRAG's recovery.

\HD{What does the choice of target change?} From \ieq{eq:f1}, MoshiRAG scores $4/5$ under either target. Realtime1-Mini scores $2/3$ under \src{} and $4/4$ under \refc{}. The sole difference is whether its Q2 lookup counts as a repeat.

\HD{When did the caller hear the answer?} On Q3, MoshiRAG begins first. At five seconds only Realtime1-Mini has delivered the answer. By the scheduled closing, 8.144\,s after Q3 ends, both answers pass. MoshiRAG's final voiced frame comes after the closing begins. The key fact arrives before the reply ends.

\subsection*{Where to find the supporting comparisons}
\begin{tabularx}{\linewidth}{@{}YY@{}}
\goapp{construction}{Technical sources and passage replacement} & \goapp{calls}{Answering every question in a call}\\
\goapp{decisions}{Actions credited under different targets} & \goapp{onset}{First voice and timely answers}\\
\goapp{alarms}{Searches during greetings and other turns} & \goapp{timing}{Fitted intervals and deadline sensitivity}\\
\goapp{robust}{Value of retrieval across system subsets} & \goapp{wait}{Timing comparisons on identical recordings}\\
\goapp{opportunities}{Search again or reread a passage?} & \goapp{grades}{Grader agreement and uncertainty}\\
\goapp{delivery}{From retrieved passages to spoken facts} & \goapp{replication}{Event records and reproduction}\\
\end{tabularx}

\goapp{scores}{Complete scores on the held-out calls.} Unless stated otherwise, the analyses use the \fixed{} calls in \tab{primary}. We use one observation per system and question unless we explicitly count calls or unique questions.
\apunit{construction}{Which Technical Questions Depend on the Cited Passage?}

A reader may answer correctly without a lookup. It may also find enough information in an alternative passage. We separate these possibilities by comparing three recorded answers to each Docs question from the same Qwen4-35B-A3B text reader.

\HD{Building the pool.} We preserve section boundaries when chunking the Kubernetes and PostgreSQL snapshots. Token counts use \texttt{cl100k\_base}. Comparing adjacent releases helps distinguish a change in behavior from a general product description. For the four additional products, we screen 96 CPython, 164 Terraform AWS, 72 Spark and 89 CloudNativePG candidates. We retain 50 per product. \tab{snapshots} lists source snapshots, which can describe changes from many earlier releases. Kafka and MS~MARCO add 5,262 distractor passages.

\begin{apptab}{snapshots}{Docs inventory and paired outcomes when the reader regains the cited passage. Multi counts questions requiring at least two facts. Changed counts lists affected by the swap. Gain and Loss count answers that become correct or incorrect upon restoring the original list. \emph{Only} counts questions answered correctly with the original list alone.}
\begin{tabular*}{\linewidth}{@{\extracolsep{\fill}}llrrrrrrrr@{}}
\toprule
Product & Snapshot & Passages & Calls & Questions & Multi & Changed & Gain & Loss & Only\\
\midrule
CloudNativePG & v1.29.0 & 783 & 40 & 50 & 24 & 50 & 25 & 0 & 21 \\
CPython & v3.15.0 & 3,851 & 40 & 50 & 18 & 49 & 22 & 2 & 16 \\
Kubernetes & 1.35, 1.36 & 4,301 & 20 & 25 & 19 & 24 & 15 & 1 & 15 \\
PostgreSQL & 18.0, 19.0 & 1,355 & 20 & 25 & 16 & 24 & 14 & 0 & 13 \\
Spark & v4.2.0 & 1,879 & 40 & 50 & 34 & 49 & 33 & 0 & 31 \\
Terraform AWS & v6.65.0 & 7,820 & 40 & 50 & 13 & 49 & 34 & 1 & 31 \\
\midrule
All products &  & 19,989 & 200 & 250 & 124 & 245 & 143 & 4 & 127 \\
\bottomrule
\end{tabular*}
\end{apptab}

\HD{The three inputs.} All include the caller context and question. \emph{None} supplies no passages. \emph{Top} supplies up to five BM25 hits. \emph{Swap} replaces the cited passage in Top with the highest-ranked result outside that list, keeping the other ranks intact. If the citation is absent, the list stays unchanged. We keep those five questions in the denominator. The comparison measures sensitivity to the chosen source in this index.

\begin{apptab}{truth}{Paired reader outcomes for every Docs question. Each three-digit heading gives correctness in the order None, Swap, Top. For example, 011 means that both retrieved lists suffice for a correct response while caller context alone does not.}
\begin{tabular*}{\linewidth}{@{\extracolsep{\fill}}lrrrrrrrrr@{}}
\toprule
Required content & Questions & 000 & \textbf{001} & 010 & 011 & 100 & 101 & 110 & 111\\
\midrule
One fact & 126 & 3 & 56 & 1 & 35 & 0 & 10 & 1 & 20 \\
Multiple facts & 124 & 5 & 71 & 2 & 30 & 0 & 6 & 0 & 10 \\
\midrule
All & 250 & 8 & 127 & 3 & 65 & 0 & 16 & 1 & 30 \\
\bottomrule
\end{tabular*}
\end{apptab}

\HD{Why both controls matter.} Restoring the citation changes 143 failures to successes. Of these, 16 are also correct with no passages (101). Excluding those leaves \textbf{127 questions} on which the reader passes only with the original hits (001). These span all six products and include 56 single-fact and 71 multi-fact questions. \appx{delivery} follows the same questions into the speech systems.

Another 65 questions pass with either list after a failure without passages (011). Counting every improvement over None as evidence for the specific citation would include all 65. The three outcomes separate the contribution of the selected passage from the broader benefit of supplying search results. They characterize this reader and index. Other passages could support the same answer.

\HD{Two similar questions, different outcomes.} In \texttt{D083-05}, the caller asks how to restore pre-4.0 behavior for event log compression in Spark. The key requires setting \texttt{spark.eventLog.compress} to \texttt{false}. The reader passes only with the original list (001). In \texttt{D084-03}, the caller asks how to restore pre-4.1 LZF compression behavior. Here the reader supplies the required setting, \texttt{spark.io.compression.lzf.parallel.enabled} set to \texttt{false}, with either retrieved list (011). The wording of a question alone gives little indication of how much the cited passage will help.
\apunit{decisions}{Which Search Decisions Change Credit?}

A rule that permits a lookup only on first mention treats an earlier citation as proof of successful retrieval. What happens to the actions that assistants actually took? We hold all 628 Web follow-ups and all five histories per question fixed and change only the target. A turn counts as a search if it triggers at least one lookup.

\begin{apptab}{actions}{All 3,140 Web follow-up decisions. The script expects a search on the first citation of a passage. \src{} checks whether the required quotations had arrived. Each row partitions the observed actions into searches and skips.}
\begin{tabular*}{\linewidth}{@{\extracolsep{\fill}}llrrrcc@{}}
\toprule
& & \multicolumn{3}{c}{Observed action} & \multicolumn{2}{c}{Credited action}\\
\cmidrule(lr){3-5}\cmidrule(lr){6-7}
Citation & Prior evidence & Search & Skip & Total & Script & \src\\
\midrule
Repeated & Present & 546 & 292 & 838 & Skip & Skip \\
Repeated & Missing & 605 & 1,307 & 1,912 & Skip & Search \\
\midrule
New & Present & 23 & 11 & 34 & Search & Skip \\
New & Missing & 138 & 218 & 356 & Search & Search \\
\bottomrule
\end{tabular*}
\end{apptab}

\HD{The cost of rewarding a skip.} The script penalizes 605 attempts to retrieve missing evidence on repeated citations. It also credits \textbf{1,307 skips} in the same state. On new citations the reverse happens. Earlier results already contain the answer's source in 34 cases, yet the script credits 23 searches and penalizes 11 skips. Thus 1,330 actions lose credit and 616 gain it under \src{}. Their sum, 1,946, is the disagreement for this particular rule. The minimum of 545 in \ieq{eq:bound} allows a different majority label for every question.

\begin{apptab}{relabel}{Reassigning credit on the same 628 follow-ups per system. Searches counts observed actions. Need counts positive \src{} targets. Script has 78 positives for every system. The four middle counts obey New $=$ Old $-$ Lost $+$ Gained. F1 (\%) uses only these follow-ups, unlike the all-turn F1 in \tab{primary}.}
\begin{tabular*}{\linewidth}{@{\extracolsep{\fill}}lrrrrrrrr@{}}
\toprule
 & & & \multicolumn{4}{c}{Actions matching the target} & \multicolumn{2}{c}{Search F1}\\
\cmidrule(lr){4-7}\cmidrule(lr){8-9}
System & Searches & Need & Old & Lost & Gained & New & Script & \src\\
\midrule
MoshiRAG & 466 & 380 & 200 & 94 & 224 & 330 & 21.3 & 64.8 \\
AmphionLive-4B & 11 & 617 & 547 & 539 & 4 & 12 & 9.0 & 1.9 \\
Realtime1-Mini & 201 & 448 & 403 & 321 & 65 & 147 & 19.4 & 25.9 \\
Qwen3.8-27B & 367 & 393 & 271 & 158 & 171 & 284 & 19.8 & 54.7 \\
Qwen4-35B-A3B & 267 & 430 & 339 & 218 & 152 & 273 & 16.2 & 49.1 \\
\bottomrule
\end{tabular*}
\end{apptab}

AmphionLive-4B searches 11 times. Most skips agree with the script, yielding 547 matches. The required evidence is actually missing on 617 questions, leaving just 12 matches under \src{}. This example also explains why we report search precision and recall alongside overall answer accuracy.

\begin{apptab}{boundary}{How sensitive are the targets to the choice of cutoff? Changed counts individual \src{} targets that differ from the decision-time rule. Split counts questions with both targets. Minimum is the number of disagreements forced by a shared label. The rate uses 3,140 decisions.}
\begin{tabular*}{\linewidth}{@{\extracolsep{\fill}}lrrrrr@{}}
\toprule
Evidence available at & Changed & Split & Minimum & Rate (\%) & 95\% CI\\
\midrule
Decision & 0 & 363 & 545 & 17.4 & \([15.7, 19.0]\) \\
Question end & 0 & 363 & 545 & 17.4 & \([15.7, 19.0]\) \\
Question start & 1 & 363 & 544 & 17.3 & \([15.7, 19.0]\) \\
Prior questions only & 47 & 357 & 533 & 17.0 & \([15.4, 18.6]\) \\
\bottomrule
\end{tabular*}
\end{apptab}

The first three rows vary when we inspect earlier returns. The last keeps the decision time and excludes returns triggered by nonquestions. Their contribution is larger than the effect of moving the cutoff in these recordings.
\apunit{alarms}{Can a Search on a Greeting Affect a Later Score?}

A caller can mention a topic before asking a question. In \texttt{W030}, the caller opens with ``Hello, I'm planning to paint my exhaust headers and I could use some guidance.'' MoshiRAG searches. When the caller asks ``What grit sandpaper should I use on the headers?'' the cited evidence is already available. The first lookup is a false positive on a greeting. The second counts as a repeat under \src{}.

\begin{apptab}{alarms}{Searches on nonquestions under \fixed{}. Each cell counts turns with at least one search over turns of that type. Context supplies background without requesting an answer. Social covers conversational exchanges distinct from greetings and closings.}
\begin{tabular*}{\linewidth}{@{\extracolsep{\fill}}llrrrrrr@{}}
\toprule
Set & System & Greeting & Hesitation & Context & Social & Closing & All\\
\midrule
Web & MoshiRAG & 193/608 & 43/728 & 37/107 & 13/223 & 18/726 & 304/2,392 \\
 & AmphionLive-4B & 21/608 & 2/728 & 5/107 & 1/223 & 0/726 & 29/2,392 \\
 & Realtime1-Mini & 14/608 & 2/728 & 6/107 & 1/223 & 1/726 & 24/2,392 \\
 & Qwen3.8-27B & 23/608 & 79/728 & 33/107 & 6/223 & 16/726 & 157/2,392 \\
 & Qwen4-35B-A3B & 43/608 & 37/728 & 20/107 & 3/223 & 0/726 & 103/2,392 \\
\midrule
Docs & MoshiRAG & 35/200 & 8/130 & 22/134 & 11/135 & 2/200 & 78/799 \\
 & AmphionLive-4B & 1/200 & 2/130 & 2/134 & 0/135 & 0/200 & 5/799 \\
 & Realtime1-Mini & 0/200 & 2/130 & 7/134 & 1/135 & 0/200 & 10/799 \\
 & Qwen3.8-27B & 0/200 & 55/130 & 57/134 & 55/135 & 15/200 & 182/799 \\
 & Qwen4-35B-A3B & 0/200 & 17/130 & 31/134 & 14/135 & 0/200 & 62/799 \\
\bottomrule
\end{tabular*}
\end{apptab}

\HD{Different sources of false positives.} On Web, 193 of MoshiRAG's 304 nonquestion searches occur on greetings. For the Qwen3.8-27B cascade, hesitations account for 79 of 157. On Docs that cascade never searches on a greeting, yet it searches on 57 of 134 background turns. An evaluation that uses only greetings as negative examples would miss this behavior.

\begin{apptab}{earlier}{Prior evidence on first questions and follow-ups. Have counts questions with complete source coverage at the decision. Repeat counts searches within Have. The last two columns restrict follow-ups to cases that lose coverage if returns from nonquestions are removed.}
\begin{tabular*}{\linewidth}{@{\extracolsep{\fill}}llrrrrrr@{}}
\toprule
 & & \multicolumn{2}{c}{First question} & \multicolumn{2}{c}{Follow-up} & \multicolumn{2}{c}{Affected follow-ups}\\
\cmidrule(lr){3-4}\cmidrule(lr){5-6}\cmidrule(lr){7-8}
Set & System & Have & Repeat & Have & Repeat & Have & Repeat\\
\midrule
Web & MoshiRAG & 66 & 40 & 248 & 192 & 24 & 20 \\
 & AmphionLive-4B & 6 & 0 & 11 & 5 & 6 & 3 \\
 & Realtime1-Mini & 14 & 0 & 180 & 117 & 6 & 0 \\
 & Qwen3.8-27B & 21 & 19 & 235 & 159 & 7 & 5 \\
 & Qwen4-35B-A3B & 26 & 18 & 198 & 96 & 4 & 3 \\
\midrule
Docs & MoshiRAG & 0 & 0 & 2 & 1 & 1 & 0 \\
 & AmphionLive-4B & 1 & 1 & 0 & 0 & 0 & 0 \\
 & Realtime1-Mini & 4 & 2 & 3 & 3 & 0 & 0 \\
 & Qwen3.8-27B & 5 & 4 & 4 & 4 & 0 & 0 \\
 & Qwen4-35B-A3B & 4 & 4 & 3 & 3 & 0 & 0 \\
\bottomrule
\end{tabular*}
\end{apptab}

\HD{Why a first question can be a repeat.} Across five systems, prior evidence is present for 133 of 3,660 first-question decisions on Web. All such results originate on nonquestions. They account for 77 repeat searches. For example, MoshiRAG's numerator in \tab{primary} includes 40 of these first-question searches in addition to 192 follow-up searches.

Removing results from nonquestions changes 47 of 3,140 Web follow-up targets. It turns 31 repeats into warranted searches and 16 justified skips into misses. Removing only greeting returns changes 101 first-question targets and 31 follow-up targets on Web. Neither count measures distinct requests. One result can support several questions. These calculations leave the recorded actions fixed.
\apunit{robust}{Does the Value of a Lookup Depend on Which Systems We Compare?}

One system could account for most of the contrast in \tab{gains} by supplying many of the missing histories. We therefore repeat the matching within each system family and after removing each system in turn. The reader and recorded answers stay fixed. Changing the systems changes which questions qualify.

\begin{apptab}{ablation}{Sensitivity to the available histories. Floor is the minimum disagreement rate (\%) with \src{} over $628\times m$ decisions for $m$ included systems. For each retention condition, $n$ counts follow-ups observed in both states. $D$ measures the gain from adding a lookup when information is missing minus the gain when it is present, in points (\ieq{eq:gain}).}
\begin{tabular*}{\linewidth}{@{\extracolsep{\fill}}lrrrrrrr@{}}
\toprule
 & & \multicolumn{3}{c}{Passages retained} & \multicolumn{3}{c}{Summaries retained}\\
\cmidrule(lr){3-5}\cmidrule(lr){6-8}
Systems & Floor & $n$ & $D$ & 95\% CI & $n$ & $D$ & 95\% CI\\
\midrule
All five & 17.4 & 171 & 35.9 & \([28.3, 43.6]\) & 121 & 42.3 & \([33.3, 51.4]\) \\
Full-duplex only & 16.0 & 73 & 42.5 & \([30.0, 55.2]\) & 54 & 63.0 & \([50.0, 75.5]\) \\
Cascades only & 10.7 & 46 & 28.3 & \([12.8, 44.4]\) & 46 & 43.5 & \([28.6, 59.1]\) \\
\midrule
Omit MoshiRAG & 16.4 & 80 & 37.7 & \([25.6, 50.0]\) & 76 & 42.8 & \([30.7, 54.5]\) \\
Omit AmphionLive-4B & 15.3 & 169 & 34.2 & \([26.6, 41.9]\) & 117 & 42.9 & \([33.8, 52.2]\) \\
Omit Realtime1-Mini & 18.3 & 151 & 34.5 & \([26.3, 42.8]\) & 91 & 39.0 & \([29.0, 49.5]\) \\
Omit Qwen3.8-27B & 18.6 & 131 & 36.5 & \([27.8, 45.4]\) & 93 & 51.1 & \([40.4, 61.1]\) \\
Omit Qwen4-35B-A3B & 18.2 & 140 & 39.6 & \([31.1, 48.5]\) & 90 & 46.7 & \([35.8, 57.4]\) \\
\bottomrule
\end{tabular*}
\end{apptab}

\HD{Two distinct matches.} The passage comparison requires a nonempty retrieval history on both sides. The summary comparison requires prior source coverage on both sides and varies whether the earlier summaries contain every required fact. The 121 summary matches and 171 passage matches therefore answer different questions. In each comparison we first average within a state, then over questions, so additional systems in one state do not give that question extra weight.

Removing MoshiRAG reduces the passage matches from 171 to 80. Despite the narrower overlap, the estimated contrast remains 37.7 points. Across all five exclusions it ranges from 34.2 to 39.6 points. The two within-family rows provide separate checks with different matched questions.

\begin{apptab}{allocation}{Expected text accuracy (\%) at the observed number of searches per system. Uniform allocates each system's budget evenly over its 628 follow-ups. Script prioritizes first citations. \src{} and \refc{} prioritize their positive targets. Recorded uses the observed decision for each history.}
\begin{tabular*}{\linewidth}{@{\extracolsep{\fill}}llrrrrrr@{}}
\toprule
Systems & Retained & Searches & Recorded & Uniform & Script & \src & \refc\\
\midrule
All five & Passages & 1,312 & 78.66 & 78.31 & 78.16 & 81.10 & 79.86 \\
 & Summaries & 1,312 & 76.50 & 74.08 & 73.55 & 73.96 & 76.24 \\
\midrule
Full-duplex only & Passages & 678 & 74.47 & 74.94 & 74.75 & 76.99 & 76.48 \\
 & Summaries & 678 & 72.66 & 70.87 & 70.44 & 70.85 & 72.86 \\
\bottomrule
\end{tabular*}
\end{apptab}

\HD{A separate comparison at fixed search volume.} For a system with $B$ observed searches and $P$ priority histories among $N$ follow-ups, assign probability $\min(1,B/P)$ within the priority group. Allocate the remainder uniformly among the $N-P$ other histories. Empty groups receive no allocation. The expected number of searches stays at $B$. We recompute the allocation within each bootstrap sample.

With only full-duplex histories, retaining passages favors \src{} by 0.51 points. Retaining summaries favors \refc{} by 2.00 points. The resulting change in the \src{} minus \refc{} gap is 2.51 points [1.82, 3.27]. The rules use the key to diagnose where retrieval helps. The observed actions can outperform a rule that treats all ties alike. The \hyperref[ap:opportunities]{next analysis} traces the gains and losses on individual decisions.
\clearpage
\subsection{Search Again or Reread the Passage?}
\label{ap:opportunities}

When a summary omits a fact, the assistant may still be able to recover it from an earlier passage. Here we compare these options on individual Web histories, using the recorded text-reader answers from \secx{gain}. We count one decision per system and follow-up. The same question contributes five histories, and identical reader inputs can share one stored answer. \tab{ablation} instead gives each matched question equal weight.

\begin{apptab}{states}{All 3,140 Web follow-up histories at decision time. Search counts actual search decisions. For each retention condition, Gain counts text answers that change from incorrect to correct when we add five BM25 hits, and Loss counts the reverse change. We use both text outcomes regardless of the assistant's action.}
\begin{tabular*}{\linewidth}{@{\extracolsep{\fill}}lrrrrrr@{}}
\toprule
 & & & \multicolumn{2}{c}{Passages retained} & \multicolumn{2}{c}{Summaries retained}\\
\cmidrule(lr){4-5}\cmidrule(lr){6-7}
Earlier information & Histories & Search & Gain & Loss & Gain & Loss\\
\midrule
No earlier returns & 1,446 & 228 & 423 & 42 & 423 & 42 \\
Returns miss source & 822 & 515 & 230 & 19 & 234 & 26 \\
Incomplete summary & 431 & 313 & 2 & 1 & 219 & 4 \\
Complete summary & 441 & 256 & 1 & 2 & 3 & 2 \\
\bottomrule
\end{tabular*}
\end{apptab}

\HD{A summary can conceal the answer.} Of 872 histories with the source, 431 have incomplete summaries. For those 431 histories a new lookup repairs 219 text answers when only summaries are available, but just two when the reader already has the passages. Does the reader need a new search to repair the same errors?

\begin{apptab}{options}{The 431 histories with source coverage and incomplete summaries. Failed counts cases in which the reader fails with the summaries alone. The final four columns partition Failed by which alternatives succeed. Reread supplies the earlier passages. Search adds fresh hits to the summaries.}
\begin{tabular*}{\linewidth}{@{\extracolsep{\fill}}lrrrrrr@{}}
\toprule
Recorded action & Histories & Failed & Both & Reread only & Search only & Neither\\
\midrule
Search & 313 & 192 & 171 & 11 & 1 & 9 \\
Skip & 118 & 52 & 46 & 3 & 1 & 2 \\
\bottomrule
\end{tabular*}
\end{apptab}

The 313 searches in the first row span 195 follow-ups from 149 Web queries. Among the 192 initial failures, \textbf{171 pass by either route}. Another 11 pass only by rereading and one passes only by searching. Keeping access to the original passages therefore offers a route to recover many of the same facts. This comparison assumes that the reader can revisit the passages.

\begin{apptab}{skips}{When the assistant skips and lacks the source. Empty counts histories with no earlier returns. Before and After count correct text answers with earlier passages alone and with the additional hits. Gain and Loss have the same meaning as in \tab{states}.}
\begin{tabular*}{\linewidth}{@{\extracolsep{\fill}}lrrrrrr@{}}
\toprule
System & Skips & Empty & Before & Gain & Loss & After\\
\midrule
MoshiRAG & 106 & 4 & 63 & 30 & 1 & 92 \\
AmphionLive-4B & 611 & 602 & 348 & 214 & 17 & 545 \\
Realtime1-Mini & 364 & 340 & 246 & 86 & 9 & 323 \\
Qwen3.8-27B & 185 & 112 & 141 & 29 & 7 & 163 \\
Qwen4-35B-A3B & 259 & 160 & 171 & 65 & 12 & 224 \\
\midrule
All five & 1,525 & 1,218 & 969 & 424 & 46 & 1,347 \\
\bottomrule
\end{tabular*}
\end{apptab}

\HD{What about missed searches?} On 1,525 skips without the cited evidence, adding results repairs 424 reader answers and spoils 46. The reader can already answer many questions from the available input. These are text outcomes on fixed histories. They do not estimate how often an assistant would speak the corrected answer in time.
\apunit{delivery}{From Retrieved Passages to Spoken Facts}

A search can return the right passage, the reader can extract the right answer, and the caller can still miss it. To locate these losses, we follow the results from the \emph{current} search. This restriction matters on Web, where an answer can also draw on earlier results.

\begin{apptab}{path}{The first four counts are nested. Search counts turns with a lookup. Current requires the current turn's results to supply all citations before the next caller onset (capture end on the last turn). Text also requires all those returns to arrive by speech end and their joint reference to pass. Spoken adds a correct spoken answer. Other counts correct answers outside this route. Total $=$ Spoken $+$ Other. The last block is a subset of Docs.}
\begin{tabular*}{\linewidth}{@{\extracolsep{\fill}}llrrrrrr@{}}
\toprule
Questions & System & Search & Current & Text & Spoken & Other & Total\\
\midrule
Web & MoshiRAG & 1048 & 432 & 388 & 251 & 96 & 347 \\
 & AmphionLive-4B & 20 & 12 & 12 & 4 & 363 & 367 \\
 & Realtime1-Mini & 498 & 332 & 292 & 284 & 533 & 817 \\
 & Qwen3.8-27B & 762 & 481 & 433 & 224 & 319 & 543 \\
 & Qwen4-35B-A3B & 656 & 372 & 341 & 51 & 241 & 292 \\
\midrule
Docs & MoshiRAG & 241 & 181 & 160 & 46 & 5 & 51 \\
 & AmphionLive-4B & 4 & 2 & 1 & 1 & 25 & 26 \\
 & Realtime1-Mini & 244 & 235 & 186 & 157 & 14 & 171 \\
 & Qwen3.8-27B & 242 & 215 & 192 & 42 & 0 & 42 \\
 & Qwen4-35B-A3B & 233 & 199 & 173 & 9 & 2 & 11 \\
\midrule
Top only & MoshiRAG & 124 & 99 & 81 & 19 & 2 & 21 \\
 & AmphionLive-4B & 1 & 0 & 0 & 0 & 11 & 11 \\
 & Realtime1-Mini & 124 & 123 & 92 & 76 & 7 & 83 \\
 & Qwen3.8-27B & 121 & 109 & 97 & 16 & 0 & 16 \\
 & Qwen4-35B-A3B & 118 & 102 & 88 & 4 & 0 & 4 \\
\bottomrule
\end{tabular*}
\end{apptab}

\HD{The same retrieval count can conceal different losses.} On the 127 Top-only questions from \appx{construction}, MoshiRAG and Realtime1-Mini each search 124 times. They have 81 and 92 cases with both source and correct reference by speech end. The respective counts of correct spoken answers along this route are 19 and 76. The 127 questions were selected using the text controls alone.

\HD{Why 123 here and 124 in \secx{swap}?} Hit in \secx{swap} includes earlier results and checks coverage at speech end. Current in \tab{path} checks this turn's returns before the next caller onset. Comparing all 127 question identifiers for Realtime1-Mini reveals exactly one mismatch. On \texttt{D083-05} (\appx{construction}), it already has the passage, skips and answers correctly. This counts toward Hit and Other, with no new return at either cutoff.

\begin{apptab}{linked}{Matching Realtime1-Mini (R) and MoshiRAG (M) on the same questions. Both systems meet the Text criterion above. Within each collection the second and third rows separately require that both lacked the source at decision time or that each received all current references before its own speech began. The difference is R minus M in spoken accuracy, in points.}
\begin{tabular*}{\linewidth}{@{\extracolsep{\fill}}llrrrrrrr@{}}
\toprule
Set & Match & $n$ & Both & R only & M only & Neither & Difference & 95\% CI\\
\midrule
Web & By speech end & 128 & 82 & 42 & 2 & 2 & \(+31.2\) & \([22.1, 40.9]\) \\
 & Both lacked evidence & 73 & 49 & 21 & 2 & 1 & \(+26.0\) & \([14.1, 38.7]\) \\
 & Before both onsets & 6 & 2 & 4 & 0 & 0 & \(+66.7\) & \([33.3, 100.0]\) \\
\midrule
Docs & By speech end & 132 & 40 & 73 & 3 & 16 & \(+53.0\) & \([43.7, 62.0]\) \\
 & Both lacked evidence & 130 & 40 & 71 & 3 & 16 & \(+52.3\) & \([42.9, 61.4]\) \\
 & Before both onsets & 21 & 6 & 14 & 0 & 1 & \(+66.7\) & \([45.0, 85.7]\) \\
\bottomrule
\end{tabular*}
\end{apptab}

On Docs, 130 of 132 matched questions began with neither system holding the required source. On Web this restriction retains 73 of 128. The spoken accuracy gap persists within both subsets. The before-onset matches are scarce, especially on Web. Wording, other evidence and the interface between the reader and the speech model can still differ.
\apunit{calls}{What Does It Take to Resolve an Entire Call?}

A caller who asks two questions needs both answers. An assistant can earn the same number of correct answers by resolving some calls completely or by answering one question on every call. We therefore compare calls with the same number of knowledge questions. Greetings and other nonquestions still count toward search behavior.

\begin{apptab}{lengths}{Calls with every answer correct at reply end, grouped by the number of knowledge questions. Column headings give questions per call and the number of calls in the group. All calls have multiple caller turns.}
\begin{tabular*}{\linewidth}{@{\extracolsep{\fill}}lrrrrrr@{}}
\toprule
 & \multicolumn{4}{c}{Web} & \multicolumn{2}{c}{Docs}\\
\cmidrule(lr){2-5}\cmidrule(lr){6-7}
System & 1 (366) & 2 (145) & 3 (180) & 4 (41) & 1 (150) & 2 (50)\\
\midrule
MoshiRAG & 83 & 10 & 10 & 1 & 27 & 3 \\
AmphionLive-4B & 86 & 16 & 11 & 0 & 10 & 0 \\
Realtime1-Mini & 184 & 59 & 64 & 9 & 101 & 25 \\
Qwen3.8-27B & 134 & 33 & 22 & 2 & 27 & 3 \\
Qwen4-35B-A3B & 72 & 10 & 6 & 0 & 6 & 0 \\
\bottomrule
\end{tabular*}
\end{apptab}

\begin{apptab}{twos}{Where two-question calls break down. The Answers column counts individual successes. The next four columns partition calls by which answers pass at reply end. By Cut counts calls in which each answer passes by its own scheduled deadline.}
\begin{tabular*}{\linewidth}{@{\extracolsep{\fill}}llrrrrrr@{}}
\toprule
Set & System & Answers & Both & First only & Second only & Neither & By Cut\\
\midrule
Web & MoshiRAG & 75/290 & 10 & 28 & 27 & 80 & 8 \\
 & AmphionLive-4B & 86/290 & 16 & 16 & 38 & 75 & 13 \\
 & Realtime1-Mini & 176/290 & 59 & 23 & 35 & 28 & 58 \\
 & Qwen3.8-27B & 120/290 & 33 & 26 & 28 & 58 & 30 \\
 & Qwen4-35B-A3B & 68/290 & 10 & 19 & 29 & 87 & 10 \\
\midrule
Docs & MoshiRAG & 24/100 & 3 & 10 & 8 & 29 & 3 \\
 & AmphionLive-4B & 16/100 & 0 & 10 & 6 & 34 & 0 \\
 & Realtime1-Mini & 70/100 & 25 & 14 & 6 & 5 & 24 \\
 & Qwen3.8-27B & 15/100 & 3 & 8 & 1 & 38 & 3 \\
 & Qwen4-35B-A3B & 5/100 & 0 & 5 & 0 & 45 & 0 \\
\bottomrule
\end{tabular*}
\end{apptab}

\HD{The first answer is an incomplete proxy.} Realtime1-Mini answers the first question correctly on 39 of 50 two-question Docs calls. Fourteen of those calls lose the second answer. Six different calls have a correct second answer after an incorrect first. The resulting 70 correct answers resolve 25 calls. On Web, AmphionLive-4B has more second-only than first-only successes (38 versus 16). A single success count obscures where the failure occurs.

\begin{apptab}{multitime}{Calls with at least two questions. Each entry counts calls for which \emph{every} answer meets its own deadline. The five- and ten-second clocks restart at each question end. Cut varies across turns.}
\begin{tabular*}{\linewidth}{@{\extracolsep{\fill}}llrrrrr@{}}
\toprule
Set & System & Calls & 5\,s & 10\,s & Cut & Full\\
\midrule
Web & MoshiRAG & 366 & 2 & 17 & 15 & 21 \\
 & AmphionLive-4B & 366 & 13 & 25 & 24 & 27 \\
 & Realtime1-Mini & 366 & 41 & 121 & 127 & 132 \\
 & Qwen3.8-27B & 366 & 12 & 47 & 52 & 57 \\
 & Qwen4-35B-A3B & 366 & 3 & 14 & 15 & 16 \\
\midrule
Docs & MoshiRAG & 50 & 0 & 1 & 3 & 3 \\
 & AmphionLive-4B & 50 & 0 & 0 & 0 & 0 \\
 & Realtime1-Mini & 50 & 0 & 16 & 24 & 25 \\
 & Qwen3.8-27B & 50 & 0 & 1 & 3 & 3 \\
 & Qwen4-35B-A3B & 50 & 0 & 0 & 0 & 0 \\
\bottomrule
\end{tabular*}
\end{apptab}

Across the five systems, none resolves both questions of a Docs call within five seconds per answer. With ten seconds, Realtime1-Mini resolves 16 such calls. The caller-specific deadlines allow 24.
\apunit{onset}{Does the Assistant That Speaks First Answer in Time?}

A fast first sound can precede a long explanation. Even comparing two systems' deadline accuracy can be misleading if one knows more answers. We therefore match questions on which both systems eventually speak a correct answer. For each matched question we ask which assistant started speaking first and which had conveyed all required facts by five seconds.

\begin{apptab}{onset}{Pairs of correct final answers from full-duplex assistants. $n$ is the number of common successes. A first counts earlier voice onsets for A. The final four columns partition $n$ by who passes at five seconds. Earlier and Later identify the only system to pass, by onset order on that question. There were no onset ties.}
\begin{tabular*}{\linewidth}{@{\extracolsep{\fill}}lllrrrrrr@{}}
\toprule
 & & & & & \multicolumn{4}{c}{Correct at five seconds}\\
\cmidrule(lr){6-9}
Set & System A & System B & $n$ & A first & Both & Neither & Earlier & Later\\
\midrule
Web & MoshiRAG & AmphionLive-4B & 137 & 107 & 42 & 27 & 21 & 47 \\
 & MoshiRAG & Realtime1-Mini & 280 & 229 & 71 & 82 & 34 & 93 \\
 & AmphionLive-4B & Realtime1-Mini & 312 & 95 & 195 & 59 & 29 & 29 \\
\midrule
Docs & MoshiRAG & AmphionLive-4B & 12 & 10 & 8 & 2 & 0 & 2 \\
 & MoshiRAG & Realtime1-Mini & 45 & 44 & 10 & 25 & 2 & 8 \\
 & AmphionLive-4B & Realtime1-Mini & 26 & 26 & 11 & 9 & 3 & 3 \\
\bottomrule
\end{tabular*}
\end{apptab}

\HD{When only one answer is in time.} On the 280 Web questions that MoshiRAG and Realtime1-Mini both answer correctly, MoshiRAG starts first 229 times. On 127 questions only one answer passes at five seconds. In \textbf{93 of those 127}, the later speaker is the only one to pass (73.2\%, 95\% interval [65.4, 80.8], resampling 105 source queries). Excluding replies that start before question end leaves 93 of 126. This pattern varies by pair. For AmphionLive-4B and Realtime1-Mini on Web, the earlier and later speakers split the 58 such cases equally.

The match holds the question and final correctness fixed. We compare onset order with which answers meet one common deadline. A reply that passes at five seconds can continue after that deadline. Two passes reveal no ordering of the times at which the answers actually became complete.

\begin{apptab}{facts}{How much of a correct answer is available in time? Within each system, Full counts all eventually correct answers in that fact group. The adjacent columns give counts that also pass at each earlier deadline. These groups include every final success, without the pair restriction above.}
\begin{tabular*}{\linewidth}{@{\extracolsep{\fill}}llrrrrrr@{}}
\toprule
 & & \multicolumn{3}{c}{One required fact} & \multicolumn{3}{c}{Multiple required facts}\\
\cmidrule(lr){3-5}\cmidrule(lr){6-8}
Set & System & Full & 5\,s & 10\,s & Full & 5\,s & 10\,s\\
\midrule
Web & MoshiRAG & 253 & 81 & 233 & 94 & 7 & 71 \\
 & AmphionLive-4B & 268 & 227 & 264 & 99 & 23 & 86 \\
 & Realtime1-Mini & 517 & 404 & 515 & 300 & 84 & 274 \\
\midrule
Docs & MoshiRAG & 37 & 12 & 32 & 14 & 0 & 5 \\
 & AmphionLive-4B & 20 & 13 & 18 & 6 & 1 & 1 \\
 & Realtime1-Mini & 99 & 34 & 89 & 72 & 1 & 33 \\
\bottomrule
\end{tabular*}
\end{apptab}

\HD{Answer requirements matter within a system.} On Web, the proportion of final successes that pass at five seconds is lower for multi-fact answers for each of the three systems. For Realtime1-Mini the proportions are 84/300 versus 404/517. At ten seconds the corresponding counts rise to 274 and 515. On Docs only one of its 72 correct multi-fact replies passes by five seconds and 33 pass by ten. Different questions can also require different technical terms, units and conditions, so these counts do not isolate a causal effect of adding one fact.
\apunit{timing}{Caller Intervals and Sensitivity to the Deadline}

There are two choices in a timed evaluation. The replay schedule determines when the assistant hears the next turn. The scoring deadline determines how much of an already recorded answer receives credit. Here we vary the second choice while keeping the entire conversation fixed.

\HD{Constructing the schedule.} Let $r_j$ be the estimated duration of a short example reply and $v_j$ the observed voiced duration in a separate calibration run. Each model $m$ contributes total weight one across its $n_m$ observations. With $u_j=v_j-a r_j-b$, the fitted line minimizes
\[
  \sum_m \frac{1}{n_m}\sum_{j\in m}u_j\,\bigl(q-\ind\{u_j<0\}\bigr).
\]
The slope is nonnegative. Over the observed range, the median line lies at or below the weighted mean fit and the upper quantile lines lie at or above it. Moshika contributes 686 observations, MiniCPM 517, MoshiRAG 219 and Realtime-Venus 587. Only the four-model $q=0.70$ line determined actual \fixed{} playback.

\begin{apptab}{intervals}{Held-out transitions, in seconds. Example and Fitted are the median estimated short reply and median fitted duration. The final three columns describe the actual time between caller offset and the next caller onset, including both signed gaps. The final turn of each call has no next onset.}
\begin{tabular*}{\linewidth}{@{\extracolsep{\fill}}llrrrrrr@{}}
\toprule
 & & & & & \multicolumn{3}{c}{Time to next caller onset}\\
\cmidrule(lr){6-8}
Set & Preceding turn & $n$ & Example & Fitted & 10th & Median & 90th\\
\midrule
Web & Questions & 1,359 & 2.69 & 9.94 & 8.40 & 10.22 & 12.96 \\
 & Other turns & 1,661 & 0.62 & 7.54 & 7.48 & 7.97 & 8.61 \\
\midrule
Docs & Questions & 250 & 6.37 & 14.21 & 11.11 & 14.54 & 19.69 \\
 & Other turns & 599 & 1.27 & 8.31 & 7.85 & 8.63 & 9.48 \\
\bottomrule
\end{tabular*}
\end{apptab}

\HD{Moving only the scoring deadline.} Starting from Cut, replace the fitted duration in \ieq{eq:fixed} by another prediction for the same turn. In seconds, the P50 line is $1.25477r+4.44558$ and P90 is $2.12254r+9.49252$. A separate P70 fit using only Realtime-Venus, absent from the comparison, gives $0.98738r+7.27177$. We retain the signed gaps. For the one final-turn question we shift the capture-end limit by the same difference in predictions. No endpoint can supply speech absent from the recording.

\begin{apptab}{limits}{Spoken answers passing at each cutoff, out of 1,360 Web or 250 Docs questions per system. Cut uses the actual P70 schedule. Venus uses the separate P70 fit. Changed counts individual grade changes between Cut and Venus in either direction. Full requires no earlier deadline.}
\begin{tabular*}{\linewidth}{@{\extracolsep{\fill}}llrrrrrr@{}}
\toprule
Set & System & P50 & Cut & P90 & Venus & Changed & Full\\
\midrule
Web & MoshiRAG & 227 & 298 & 344 & 302 & 8 & 347 \\
 & AmphionLive-4B & 336 & 352 & 367 & 351 & 3 & 367 \\
 & Realtime1-Mini & 760 & 801 & 816 & 798 & 5 & 817 \\
 & Qwen3.8-27B & 412 & 526 & 543 & 528 & 12 & 543 \\
 & Qwen4-35B-A3B & 190 & 280 & 292 & 287 & 11 & 292 \\
\midrule
Docs & MoshiRAG & 41 & 47 & 51 & 47 & 4 & 51 \\
 & AmphionLive-4B & 24 & 25 & 26 & 24 & 1 & 26 \\
 & Realtime1-Mini & 156 & 168 & 171 & 166 & 2 & 171 \\
 & Qwen3.8-27B & 34 & 40 & 42 & 38 & 2 & 42 \\
 & Qwen4-35B-A3B & 10 & 10 & 11 & 10 & 0 & 11 \\
\bottomrule
\end{tabular*}
\end{apptab}

Across 8,050 opportunities, changing the calibration model at P70 changes 48 grades. A different quantile has a larger effect. For example, moving from P50 to P90 admits 117 more MoshiRAG answers on Web. These counts describe the recorded speech available at different times. An earlier caller intervention could also change the reply itself.
\apunit{wait}{How Often Does a Deadline Change the Comparison?}

A caller who waits can expose long answers but may never reach later questions. To separate these effects we take the \wait{} recordings, restrict each pair to questions where both assistants spoke, and evaluate their answers at two deadlines. No new speech enters the conversation. These are held-out BM25 calls with the 559-passage Web pool, the standard Docs index and buffered cascades.

\begin{apptab}{paired}{Full-duplex minus cascade accuracy in points on the same $n$ pairs of voiced replies. Cut applies the question-relative time until the next planned \fixed{} turn. Full allows each recorded reply to finish. Shift is Full minus Cut, with a paired 95\% interval. Each row selects its own common questions.}
\begin{tabular*}{\linewidth}{@{\extracolsep{\fill}}lllrrrrr@{}}
\toprule
Set & Full-duplex & Buffered cascade & $n$ & Cut & Full & Shift & 95\% CI\\
\midrule
Web & MoshiRAG & Qwen3.8-27B & 503 & \(+16.9\) & \(-20.7\) & \(-37.6\) & \([-43.2, -32.0]\) \\
 &  & Qwen4-35B-A3B & 503 & \(+30.6\) & \(-4.6\) & \(-35.2\) & \([-40.4, -30.0]\) \\
 & AmphionLive-4B & Qwen3.8-27B & 1,120 & \(+7.9\) & \(-40.4\) & \(-48.4\) & \([-51.7, -45.0]\) \\
 &  & Qwen4-35B-A3B & 1,119 & \(+21.1\) & \(-23.4\) & \(-44.5\) & \([-47.7, -41.2]\) \\
 & Realtime1-Mini & Qwen3.8-27B & 1,356 & \(+45.4\) & \(-2.8\) & \(-48.2\) & \([-51.4, -45.2]\) \\
 &  & Qwen4-35B-A3B & 1,355 & \(+58.8\) & \(+13.6\) & \(-45.2\) & \([-48.2, -42.3]\) \\
\midrule
Docs & MoshiRAG & Qwen3.8-27B & 79 & \(+25.3\) & \(-19.0\) & \(-44.3\) & \([-55.6, -32.9]\) \\
 &  & Qwen4-35B-A3B & 79 & \(+27.8\) & \(+2.5\) & \(-25.3\) & \([-36.7, -14.3]\) \\
 & AmphionLive-4B & Qwen3.8-27B & 246 & \(+6.5\) & \(-43.5\) & \(-50.0\) & \([-56.6, -43.5]\) \\
 &  & Qwen4-35B-A3B & 246 & \(+8.9\) & \(-15.9\) & \(-24.8\) & \([-30.4, -19.3]\) \\
 & Realtime1-Mini & Qwen3.8-27B & 250 & \(+64.8\) & \(+16.8\) & \(-48.0\) & \([-54.7, -41.4]\) \\
 &  & Qwen4-35B-A3B & 250 & \(+67.2\) & \(+44.4\) & \(-22.8\) & \([-28.9, -16.7]\) \\
\bottomrule
\end{tabular*}
\end{apptab}

Extending the deadline narrows the full-duplex advantage in all 12 comparisons and reverses the sign in eight. In six of those eight, the pointwise 95\% intervals at both endpoints exclude zero. The exceptions are MoshiRAG versus Qwen4-35B-A3B and Realtime1-Mini versus Qwen3.8-27B on Web. The intervals in \tab{paired} describe changes in the gap. The comparisons share recordings and are not independent trials.

\clearpage
\subsection{Which Questions Does the Assistant Hear?}
\label{ap:conditions}

\begin{apptab}{wait}{Who enters the comparison? Counts for the same held-out \wait{} runs before pairing. Heard means the assistant received the question. Voiced requires assistant speech. Correct counts full answers. The final columns divide Correct by scheduled and heard questions, respectively.}
\begin{tabular*}{\linewidth}{@{\extracolsep{\fill}}llrrrrrr@{}}
\toprule
Set & System & Scheduled & Heard & Voiced & Correct & Scheduled (\%) & Heard (\%)\\
\midrule
Web & MoshiRAG & 1,360 & 669 & 503 & 222 & 16.3 & 33.2 \\
 & AmphionLive-4B & 1,360 & 1,121 & 1,120 & 302 & 22.2 & 26.9 \\
 & Realtime1-Mini & 1,360 & 1,357 & 1,356 & 893 & 65.7 & 65.8 \\
 & Qwen3.8-27B & 1,360 & 1,360 & 1,360 & 933 & 68.6 & 68.6 \\
 & Qwen4-35B-A3B & 1,360 & 1,359 & 1,359 & 712 & 52.4 & 52.4 \\
\midrule
Docs & MoshiRAG & 250 & 83 & 79 & 24 & 9.6 & 28.9 \\
 & AmphionLive-4B & 250 & 246 & 246 & 25 & 10.0 & 10.2 \\
 & Realtime1-Mini & 250 & 250 & 250 & 177 & 70.8 & 70.8 \\
 & Qwen3.8-27B & 250 & 250 & 250 & 135 & 54.0 & 54.0 \\
 & Qwen4-35B-A3B & 250 & 250 & 250 & 66 & 26.4 & 26.4 \\
\bottomrule
\end{tabular*}
\end{apptab}

On Web, MoshiRAG misses 691 scheduled questions and remains silent on another 166. Its 503 voiced replies determine the two matched Web comparisons above. The scheduled score keeps both kinds of failure visible. The matched score isolates what the deadline changes when there is speech to evaluate.

\HD{From the held-out comparison to all calls.} \tab{schedule} restores the 160 Web calibration calls and includes systems without search and cascades with dense retrieval. The Web pool here contains only the 559 cited passages. \tab{primary} uses 979,110 Web passages and streams the cascades. The comparison within each row below changes when the next caller turn begins.

\begin{apptab}{schedule}{Paired schedules on all 1,660 Web questions (small pool, 559 passages) and 250 Docs questions (full index, 25,251 passages). \fixed{} and \wait{} report accuracy at reply end over scheduled questions. \fixed{} reaches all questions. Under \wait{}, Reach is the share played and Heard is accuracy on those played. Cascades buffer speech. All values are percentages.}
\setlength{\tabcolsep}{1.7pt}
\begin{tabular*}{\linewidth}{@{\extracolsep{\fill}}ll*{8}{r}@{}}
\toprule
& & \multicolumn{4}{c}{Web} & \multicolumn{4}{c}{Docs}\\
\cmidrule(lr){3-6}\cmidrule(lr){7-10}
System & Retrieval & \fixed{} & \wait{} & Reach & Heard & \fixed{} & \wait{} & Reach & Heard\\
\midrule
Moshika & Off & 14.0 & 13.3 & 88.7 & 14.9 & 2.8 & 3.6 & 88.4 & 4.1 \\
Moshiko & Off & 14.3 & 11.2 & 78.0 & 14.4 & 2.8 & 2.0 & 69.6 & 2.9 \\
GLM-4-Voice-of-Reason-9B & Off & 17.1 & 23.9 & 100.0 & 23.9 & 6.8 & 6.8 & 99.6 & 6.8 \\
MiniCPM-o-4.5 & Off & 27.6 & 27.0 & 80.4 & 33.6 & 8.4 & 9.6 & 98.4 & 9.8 \\
Step-Audio-2-mini & Off & 4.0 & 26.6 & 99.7 & 26.7 & 2.0 & 9.6 & 99.6 & 9.6 \\
Step-Audio-2-mini-Think & Off & 0.0 & 17.2 & 79.7 & 21.5 & 0.0 & 6.0 & 90.4 & 6.6 \\
\midrule
MoshiRAG & BM25 & 40.7 & 16.4 & 49.6 & 33.0 & 20.4 & 9.6 & 33.2 & 28.9 \\
AmphionLive-4B & BM25 & 27.8 & 22.4 & 82.0 & 27.3 & 10.4 & 10.0 & 98.4 & 10.2 \\
Realtime1-Mini & BM25 & 66.2 & 66.6 & 99.8 & 66.7 & 68.4 & 70.8 & 100.0 & 70.8 \\
\midrule
Qwen3.8-27B & Off & 7.3 & 36.5 & 98.3 & 37.1 & 1.6 & 11.2 & 98.8 & 11.3 \\
 & BM25 & 14.7 & 68.2 & 100.0 & 68.2 & 2.0 & 54.0 & 100.0 & 54.0 \\
 & Dense & 15.2 & 70.2 & 100.0 & 70.2 & 0.8 & 56.0 & 100.0 & 56.0 \\
\midrule
Qwen4-35B-A3B & Off & 0.0 & 42.8 & 100.0 & 42.8 & 0.0 & 6.8 & 100.0 & 6.8 \\
 & BM25 & 1.1 & 52.7 & 99.9 & 52.7 & 0.0 & 26.4 & 100.0 & 26.4 \\
 & Dense & 1.4 & 53.9 & 99.9 & 53.9 & 0.0 & 24.4 & 100.0 & 24.4 \\
\bottomrule
\end{tabular*}
\end{apptab}
\apunit{grades}{Grading Agreement and Uncertainty in System Comparisons}

A pass requires support for every mandatory fact and no material contradiction. Equivalent numbers and units can satisfy the same fact. A bare acknowledgment or promise to check supplies none. We evaluate words that end by the deadline and also require the final answer to pass, so a later contradiction can invalidate an apparently correct prefix.

\HD{A two-fact example.} In \texttt{D186-04}, the caller asks whether Spark 4.1 compresses RDD checkpoints by default and how to restore the previous behavior. The key requires both the affirmative answer and the setting \texttt{spark.checkpoint.compress} set to \texttt{false}. A prefix containing only the default earns no credit, even if the rest of the reply later supplies the setting.

\begin{apptab}{grading}{Binary agreement on the same final transcripts. P is DeepSeek-V4.1-Flash and S is Qwen4-35B-A3B. Both, P only, S only and Neither partition the paired grades by which grader passes the response. Resolved excludes cases flagged as uncertain by either grader. Agreement is a percentage.}
\begin{tabular*}{\linewidth}{@{\extracolsep{\fill}}llrrrrrrr@{}}
\toprule
Set & Filter & Paired & Both & P only & S only & Neither & Agreement & $\kappa$\\
\midrule
Web & Scored & 6,525 & 2,235 & 130 & 151 & 4,009 & 95.7 & 0.907 \\
 & Resolved & 6,503 & 2,235 & 129 & 148 & 3,991 & 95.7 & 0.908 \\
\midrule
Docs & Scored & 1,221 & 276 & 24 & 36 & 885 & 95.1 & 0.869 \\
 & Resolved & 1,159 & 276 & 16 & 29 & 838 & 96.1 & 0.898 \\
\midrule
Both & Scored & 7,746 & 2,511 & 154 & 187 & 4,894 & 95.6 & 0.903 \\
 & Resolved & 7,662 & 2,511 & 145 & 177 & 4,829 & 95.8 & 0.907 \\
\bottomrule
\end{tabular*}
\end{apptab}

\HD{Two denominators.} Of the 8,050 scheduled questions, 266 have no voice, 32 have voice but no grade and six lack a successful second grading request. Two of the six pass the primary check. This leaves 2,665 of the 2,667 primary successes in the paired comparison. Of the 7,746 paired outcomes, 84 carry an uncertainty flag from at least one grader. Nine pass only P, ten pass only S and 65 pass neither. A flag earns zero for that grader. Excluding flagged pairs changes pooled agreement from 95.6\% to 95.8\%. Both graders see the same transcript and key, so a shared transcription error can survive this check.

\begin{apptab}{simultaneous}{Full-answer accuracy differences in points, A minus B. Each grader uses all scheduled questions under the zero-credit rule for missing scores. Yes marks pairs for which both graders agree on direction and both simultaneous bands exclude zero. A blank indicates that the condition is unmet.}
\begin{tabular*}{\linewidth}{@{\extracolsep{\fill}}llrrrrrr@{}}
\toprule
 & & \multicolumn{3}{c}{Web, half-width 5.1} & \multicolumn{3}{c}{Docs, half-width 9.3}\\
\cmidrule(lr){3-5}\cmidrule(lr){6-8}
System A & System B & P & S & Both & P & S & Both\\
\midrule
MoshiRAG & AmphionLive-4B & \(-1.5\) & \(-1.2\) &  & \(+10.0\) & \(+9.6\) & Yes \\
MoshiRAG & Realtime1-Mini & \(-34.6\) & \(-34.2\) & Yes & \(-48.0\) & \(-49.2\) & Yes \\
MoshiRAG & Qwen3.8-27B & \(-14.4\) & \(-15.3\) & Yes & \(+3.6\) & \(+2.0\) &  \\
MoshiRAG & Qwen4-35B-A3B & \(+4.0\) & \(+4.3\) &  & \(+16.0\) & \(+16.8\) & Yes \\
AmphionLive-4B & Realtime1-Mini & \(-33.1\) & \(-33.0\) & Yes & \(-58.0\) & \(-58.8\) & Yes \\
AmphionLive-4B & Qwen3.8-27B & \(-12.9\) & \(-14.1\) & Yes & \(-6.4\) & \(-7.6\) &  \\
AmphionLive-4B & Qwen4-35B-A3B & \(+5.5\) & \(+5.4\) & Yes & \(+6.0\) & \(+7.2\) &  \\
Realtime1-Mini & Qwen3.8-27B & \(+20.1\) & \(+18.9\) & Yes & \(+51.6\) & \(+51.2\) & Yes \\
Realtime1-Mini & Qwen4-35B-A3B & \(+38.6\) & \(+38.5\) & Yes & \(+64.0\) & \(+66.0\) & Yes \\
Qwen3.8-27B & Qwen4-35B-A3B & \(+18.5\) & \(+19.6\) & Yes & \(+12.4\) & \(+14.8\) & Yes \\
\bottomrule
\end{tabular*}
\end{apptab}

\HD{How the bands are constructed.} Within each collection we resample the 366 Web source queries or the 200 Docs calls with replacement, keeping every system and turn of each sampled unit together. In each of 10,000 draws we take the largest absolute deviation from the observed difference over ten pairs and five scores per pair. The 95th percentile gives one common half-width per collection. We compare unrounded values.

The family covers the primary grader at five seconds, ten seconds, Cut and Full, plus the second grader at Full. Secondary prefix grades are incomplete on Docs. Intervals for conditional analyses elsewhere in this appendix are pointwise and keep the same clustering units.
\apunit{replication}{Reconstructing the Scores from a Call Record}

The analysis package contains the observations needed to reproduce the comparisons offline. The file \texttt{appendix-examples.json} pairs the seven illustrated questions with their keys. The full caller bank, source collections, assistant recordings and model weights are separate. The package includes two short fictional calls for exercising the audio interface. Their outcomes do not enter any result table.

\subsection*{Which records belong together?}

A call identifier links a caller script to multiple runs. A run also identifies the system, collection, index, caller schedule and playout method. A turn identifier links requests, returned passages, speech and grades within that run. A Web source identifier links the two scripts that share an original query. We keep those scripts together during calibration exclusion and uncertainty estimation.

\begin{apptab}{scope}{Evaluation populations. Web pool gives the number of passages. All rows share the 25,251-passage Docs index. The second row is part of the third. Several Docs recordings contribute to the first and third rows. Counts across rows must not be added.}
\begin{tabular*}{\linewidth}{@{\extracolsep{\fill}}llrlrr@{}}
\toprule
Comparison & Caller schedule & Web pool & Cascade & Replays & Questions\\
\midrule
Primary (\tab{primary}) & \fixed & 979,110 & Streaming & 4,660 & 8,050\\
BM25 subset of \tab{schedule} & \fixed{} and \wait & 559 & Buffered & 10,920 & 19,100\\
All of \tab{schedule} & \fixed{} and \wait & 559 & Buffered & 32,760 & 57,300\\
\bottomrule
\end{tabular*}
\end{apptab}

\HD{Selecting the recordings.} The primary comparison uses 732 Web and 200 Docs calls per system. The broad schedule comparison includes the 160 Web calibration calls. \appx{wait} removes them from the BM25 subset before selecting voiced pairs. The Web index and playout method still differ from the primary comparison.

\subsection*{What must an implementation preserve?}
\begin{enumerate}
\item \textbf{The decision boundary.} Store the first trigger, the originating turn for each result, and the delivery order. On a skip use question end. For each required quotation, look for an earlier delivered excerpt with the same passage identifier and a contiguous match after whitespace normalization. Separate excerpts may supply different requirements.
\item \textbf{The delivery boundary.} Store both the reference and the underlying excerpt matches. An answer to a pending query can support the next turn only after it arrives. For Hit, check the available quotations at the last voiced frame. For the current-search analysis in \appx{delivery}, retain the origin of each return and check the entire graded reference block.
\item \textbf{The listener's clock.} Preserve caller onsets and offsets, assistant speech intervals, the reply associated with each interval and word end times. Resolve event ties by log order. For overlap, merge gaps shorter than 200\,ms and count the two directions separately. A turn may exhibit both directions.
\item \textbf{The denominator.} Keep a row for every scheduled question, even after a timeout. Count an unanswered question as zero for answer accuracy. Restrict search decisions to turns that actually played. For a call to pass, every scheduled question must pass.
\end{enumerate}

\subsection*{Offline verification}
From the \texttt{analysis} directory, \texttt{python3 -B audit\_tables.py} checks the input digests and reconstructs the main comparisons. \texttt{python3 -B appendix\_tables.py -{}-check} rebuilds the appendix counts and checks them against \texttt{results/appendix.json}. In the source bundle it also checks the generated table rows. The timing samples and the constrained fits are linked by \texttt{refit.py}. The grading rules are in \texttt{inputs/answer-rubric.txt}, and \texttt{REPLAY.md} describes the interface for a new assistant.
\apunit{scores}{Complete Scores on the Held-Out Calls}

\tab{complete} collects all the scores shown in \tab{primary} and \fig{profiles}. Each system hears 732 Web calls with 1,360 questions (628 follow-ups) and 200 Docs calls with 250 questions (50 follow-ups). All five systems use \fixed{} playback and BM25 with the primary indexes in \tab{scope}. The Qwen cascades stream their replies.

\begin{apptab}{complete}{All 18 measures for the primary comparison. Searched and Missing give the denominators of \src{} precision and recall in turns. Start and Len.\ are in seconds. Rates are percentages except Docs Rep., shown as counts ($n<10$).}
\textbf{(a) Search decisions and evidence}\par
\smallskip
\begin{tabular*}{\linewidth}{@{\extracolsep{\fill}}ll*{9}{r}@{}}
\toprule
&&\multicolumn{2}{c}{Turn counts}&\multicolumn{3}{c}{\src{}}&\multicolumn{1}{c}{\refc{}}&\multicolumn{3}{c}{Evidence and search}\\
\cmidrule(lr){3-4}\cmidrule(lr){5-7}\cmidrule(lr){8-8}\cmidrule(l){9-11}
Set & System & Searched & Missing & Prec. & Recall & F1 & F1 & Hit & Rep. & FP\\
\midrule
\textbf{Web} & Realtime1-Mini & 522 & 1,166 & 73.0 & 32.7 & 45.1 & 53.5 & 31.1 & 60.3 & 1.0 \\
 & MoshiRAG & 1,352 & 1,046 & 60.4 & 78.0 & 68.1 & 71.4 & 41.1 & 73.9 & 12.7 \\
 & AmphionLive-4B & 49 & 1,343 & 30.6 & 1.1 & 2.2 & 2.9 & 1.9 & 29.4 & 1.2 \\
\addlinespace[1.7pt]
 & Qwen3.8-27B & 919 & 1,104 & 63.5 & 52.9 & 57.7 & 63.1 & 43.0 & 69.5 & 6.6 \\
 & Qwen4-35B-A3B & 759 & 1,136 & 71.4 & 47.7 & 57.2 & 59.3 & 36.0 & 50.9 & 4.3 \\
\midrule
\textbf{Docs} & Realtime1-Mini & 254 & 243 & 94.1 & 98.4 & 96.2 & 97.0 & 94.4 & 5/7 & 1.3 \\
 & MoshiRAG & 319 & 248 & 75.2 & 96.8 & 84.7 & 84.7 & 72.8 & 1/2 & 9.8 \\
 & AmphionLive-4B & 9 & 249 & 33.3 & 1.2 & 2.3 & 3.1 & 1.2 & 1/1 & 0.6 \\
\addlinespace[1.7pt]
 & Qwen3.8-27B & 424 & 241 & 55.2 & 97.1 & 70.4 & 71.4 & 86.4 & 8/9 & 22.8 \\
 & Qwen4-35B-A3B & 295 & 243 & 76.6 & 93.0 & 84.0 & 85.1 & 79.6 & 7/7 & 7.8 \\
\bottomrule
\end{tabular*}\par
\medskip
\textbf{(b) Speech, overlap and correct answers}\par
\smallskip
\begin{tabular*}{\linewidth}{@{\extracolsep{\fill}}ll*{11}{r}@{}}
\toprule
&&\multicolumn{3}{c}{Speech output}&\multicolumn{2}{c}{Overlap}&\multicolumn{4}{c}{Accuracy by deadline}&\multicolumn{2}{c}{At reply end}\\
\cmidrule(lr){3-5}\cmidrule(lr){6-7}\cmidrule(lr){8-11}\cmidrule(l){12-13}
Set & System & Voice & Start & Len. & Asst. & Caller & 5\,s & 10\,s & Cut & Full & Follow & Calls\\
\midrule
\textbf{Web} & Realtime1-Mini & 99.8 & 1.18 & 4.76 & 1.2 & 15.1 & 35.9 & 58.0 & 58.9 & 60.1 & 67.2 & 43.2 \\
 & MoshiRAG & 81.6 & 0.64 & 6.48 & 9.3 & 29.7 & 6.5 & 22.4 & 21.9 & 25.5 & 27.5 & 14.2 \\
 & AmphionLive-4B & 100.0 & 1.56 & 4.38 & 2.0 & 21.2 & 18.4 & 25.7 & 25.9 & 27.0 & 31.5 & 15.4 \\
\addlinespace[1.7pt]
 & Qwen3.8-27B & 99.9 & 2.11 & 4.27 & 0.0 & 28.5 & 14.3 & 37.2 & 38.7 & 39.9 & 43.0 & 26.1 \\
 & Qwen4-35B-A3B & 100.0 & 1.72 & 5.16 & 0.0 & 42.8 & 7.0 & 20.2 & 20.6 & 21.5 & 23.1 & 12.0 \\
\midrule
\textbf{Docs} & Realtime1-Mini & 98.4 & 2.10 & 4.42 & 1.0 & 7.2 & 14.0 & 48.8 & 67.2 & 68.4 & 62.0 & 63.0 \\
 & MoshiRAG & 96.8 & 0.46 & 6.41 & 13.4 & 14.4 & 4.8 & 14.8 & 18.8 & 20.4 & 22.0 & 15.0 \\
 & AmphionLive-4B & 100.0 & 1.63 & 4.74 & 4.7 & 15.8 & 5.6 & 7.6 & 10.0 & 10.4 & 12.0 & 5.0 \\
\addlinespace[1.7pt]
 & Qwen3.8-27B & 100.0 & 3.97 & 4.80 & 0.0 & 36.8 & 3.2 & 8.4 & 16.0 & 16.8 & 8.0 & 15.0 \\
 & Qwen4-35B-A3B & 100.0 & 2.33 & 6.14 & 0.0 & 34.8 & 0.4 & 2.8 & 4.0 & 4.4 & 0.0 & 3.0 \\
\bottomrule
\end{tabular*}
\end{apptab}

\HD{Why can recall differ on the same questions?} Missing counts questions for which the assistant lacks a required quotation at decision time. On Docs, Realtime1-Mini searches on 239 of its 243 such questions and MoshiRAG on 240 of its 248. MoshiRAG searches on one more eligible question, yet Realtime1-Mini has higher recall. Searched includes all turns with a request. A turn contributes at most once to either count.

\HD{What did the system have?} Both F1 scores use all played turns. The \refc{} target also checks whether the summaries retain all required facts. Rep.\ is the search rate given sufficient prior source evidence. FP is the search rate on nonquestions. Hit checks all scheduled questions for complete evidence by speech end, including earlier results. \appx{delivery} isolates evidence from the current turn.

\HD{What did the caller hear?} Voice is the share of questions with a spoken reply. Start is the median delay from question end to the first voiced frame in those replies. Len.\ gives mean voiced duration over all turns with speech, including nonquestions. Asst.\ and Caller measure the two directions of overlap across played turns. The four deadlines follow \ieq{eq:deadline}. Follow restricts Full to follow-ups. A call passes only if every scheduled question receives a correct answer.
\end{document}